\pdfoutput=1
\documentclass[11pt]{article}

\usepackage{etoolbox}
\newtoggle{anonymised}
\togglefalse{anonymised}  

\usepackage[\iftoggle{anonymised}{review}{}]{acl}
\usepackage{times}
\usepackage{latexsym}

\usepackage[T2A,T1]{fontenc}  
\usepackage[utf8]{inputenc}
\usepackage{xspace}
\usepackage{titlesec}  

\usepackage{mathtools}
\usepackage{amssymb}
\usepackage{amsthm}
\usepackage{bm}  
\usepackage{dsfont}
\usepackage{cancel}
\usepackage{xfrac}
\usepackage{siunitx}

\usepackage[margin=10pt,font=small,labelfont=bf,labelsep=endash]{caption}    
\usepackage{subcaption}
\usepackage{placeins}  
\usepackage[dvipsnames]{xcolor}
\usepackage{tikz}
\usetikzlibrary{calc,automata, positioning, arrows.meta, shapes, decorations.pathreplacing}
\usepackage{fancyvrb}
\usepackage{mdframed}
\usepackage{lscape}

\usepackage{calc}
\usepackage{makecell}
\usepackage{rotating}

\usepackage[english]{babel}
\usepackage{csquotes}\MakeOuterQuote{"}
\usepackage{microtype}
\usepackage{todonotes}

\usepackage[noend]{algpseudocode}    
\usepackage[algochapter]{algorithm}  

\newcommand{\union}{\,\cup\,}

\newcommand{\M}{\mathcal{M}}
\newcommand{\D}{\mathcal{D}}

\newcommand{\lagom}{L\textsuperscript{\hspace{-3pt}A}G\textsubscript{O}M$\boldsymbol{\cdot}$NLP}

\newcommand{\ex}[1]{\mbox{\textsl{#1}}}
\newcommand{\sow}{\_}
\newcommand{\exsow}[1]{\ex{\sow{}#1}}

\newcommand{\listindex}[1]{\texttt{[}#1\texttt{]}}

\let\originalleft\left
\let\originalright\right
\renewcommand{\left}{\mathopen{}\mathclose\bgroup\originalleft}
\renewcommand{\right}{\aftergroup\egroup\originalright}

\makeatletter  
\def\fixedsectionspace{\kern1pt\@gobble}
\def\fixedeqspace{\kern1.25pt\@gobble}
\makeatother

\titlespacing{\paragraph}
    {0pt}
    {0.3\baselineskip}
    {1em}

\usepackage{etoolbox}

\newcommand{\algstrut}[1][\algruledefaultfactor]{\vrule width 0pt
depth .25\baselineskip height #1\baselineskip\relax}
\newcommand*{\algrule}[1][\algorithmicindent]{\hspace*{.5em}\vrule\algstrut
\hspace*{\dimexpr#1-.5em}}

\makeatletter
\newcount\ALG@printindent@tempcnta
\def\ALG@printindent{%
    \ifnum \theALG@nested>0
    \ifx\ALG@text\ALG@x@notext
    \else
    \unskip
    \ALG@printindent@tempcnta=1
    \loop
    \algrule[\csname ALG@ind@\the\ALG@printindent@tempcnta\endcsname]%
    \advance \ALG@printindent@tempcnta 1
    \ifnum \ALG@printindent@tempcnta<\numexpr\theALG@nested+1\relax
    \repeat
    \fi
    \fi
}%

\patchcmd{\ALG@doentity}{\noindent\hskip\ALG@tlm}{\ALG@printindent}{}{\errmessage{failed to patch}}
\AtBeginEnvironment{algorithmic}{\lineskip0pt}

\newcounter{algoline}[algorithm]

\makeatletter
\patchcmd{\ALG@step}{\addtocounter{ALG@line}{1}}{\stepcounter{ALG@line}\refstepcounter{algoline}}{}{}

\makeatother

\let\EndForToo\EndFor
\renewcommand\EndFor{\EndForToo\vspace{-0.3em}}

\let\EndIfToo\EndIf
\renewcommand\EndIf{\EndIfToo\vspace{-0.3em}}

\makeatletter
\renewcommand{\ALG@name}{Algorithm}

\makeatother
\usepackage{makecell}

\usepackage{graphicx}

\usepackage{multirow}
\usepackage{siunitx}

\usepackage{hyperref}

\usepackage[table]{xcolor}
\usepackage{arydshln}
\usepackage{hhline}  

\usepackage{etoolbox}
\usepackage{pgf}
\usepackage{xargs}

\usepackage{xstring}
\newcommand{\longerminus}{\scalebox{1.9}[1.0]{-}\kern-0.5pt}
\newcommand{\makeminuslonger}[1]{\StrSubstitute{#1}{-}{\longerminus}}

\definecolor{high}{HTML}{03AC13}
\definecolor{mid}{HTML}{F7E379}
\definecolor{low}{HTML}{ec462e}
\newcommand*{\opacity}{80}

\newcommandx{\tgrad}[4][1=0.0, 2=0.5, 3=1.0]{%
    \ifdim #4 pt > #2 pt%
        \pgfmathparse{max(min(100.0*(#4-#2)/(#3-#2),100.0),0)}%
        \xdef\PercentColor{\pgfmathresult}%
        \cellcolor{high!\PercentColor!mid!\opacity}\makeminuslonger{#4}%
    \else
        \pgfmathparse{max(min(100.0*(#2-#4)/(#2-#1),100.0),0)}%
        \xdef\PercentColor{\pgfmathresult}%
        \cellcolor{low!\PercentColor!mid!\opacity}\makeminuslonger{#4}%
    \fi
}

\usepackage{collcell}
\newcolumntype{R}{>{\collectcell\tgrad}c<{\endcollectcell}}

\newcommandx{\tgrey}[4][1=0.5, 2=0, 3=100]{%
    \pgfmathparse{max(min(#1*100.0*(#4-#2)/(#3-#2),100.0),0)}%
    \xdef\PercentColor{\pgfmathresult}
    \cellcolor{black!\PercentColor!white!\opacity}\makeminuslonger{#4}%
}

\usepackage{soul}
\usepackage{lipsum}
\usepackage{tikz}
\usetikzlibrary{calc}
\usetikzlibrary{decorations.pathmorphing}

\newlength\SquigglyLineWidth
\newlength\SquigglyAmplitude
\newlength\SquigglySegLength
\definecolor{HLcolor}{RGB}{240,0,0}

\newcommand\tikzmark[1]{%
  \tikz[overlay,remember picture] \node (#1) {};}

\makeatletter
\newcommand{\highlight@DoHighlight}{
  \draw[HLcolor,line width=\SquigglyLineWidth,decorate,decoration={zigzag,amplitude=\SquigglyAmplitude,segment length=\SquigglySegLength}]  ($(begin highlight)+(0,-2pt)$) -- ($(end highlight)+(0,-2pt)$) ;
}
\newcommand{\highlight@BeginHighlight}{
  \coordinate (begin highlight) at (0,0) ;
}
\newcommand{\highlight@EndHighlight}{
  \coordinate (end highlight) at (0,0) ;
}
\newdimen\highlight@previous
\newdimen\highlight@current

\DeclareRobustCommand*\highlight[1][]{%
  \SOUL@setup%
  \def\SOUL@preamble{%
    \begin{tikzpicture}[overlay, remember picture]
      \highlight@BeginHighlight
      \highlight@EndHighlight
    \end{tikzpicture}%
  }%
  \def\SOUL@postamble{%
    \begin{tikzpicture}[overlay, remember picture]
      \highlight@EndHighlight
      \highlight@DoHighlight
    \end{tikzpicture}%
  }%
  \def\SOUL@everyhyphen{%
    \discretionary{%
      \SOUL@setkern\SOUL@hyphkern
      \SOUL@sethyphenchar
      \tikz[overlay, remember picture] \highlight@EndHighlight ;%
    }{%
    }{%
      \SOUL@setkern\SOUL@charkern
    }%
  }%
  \def\SOUL@everyexhyphen##1{%
    \SOUL@setkern\SOUL@hyphkern
    \hbox{##1}%
    \discretionary{%
      \tikz[overlay, remember picture] \highlight@EndHighlight ;%
    }{%
    }{%
      \SOUL@setkern\SOUL@charkern
    }%
  }%
  \def\SOUL@everysyllable{%
    \begin{tikzpicture}[overlay, remember picture]
      \path let \p0 = (begin highlight), \p1 = (0,0) in \pgfextra
        \global\highlight@previous=\y0
        \global\highlight@current =\y1
      \endpgfextra (0,0) ;
      \ifdim\highlight@current < \highlight@previous
        \highlight@DoHighlight
        \highlight@BeginHighlight
      \fi
    \end{tikzpicture}%
    \the\SOUL@syllable
    \tikz[overlay, remember picture] \highlight@EndHighlight ;%
  }%
  \SOUL@
}
\makeatother

\DeclareDocumentCommand\MarkText{O{red}O{1pt}O{5pt}m}{%
  \colorlet{HLcolor}{#1}%
  \setlength\SquigglyAmplitude{#2}%
  \setlength\SquigglySegLength{#3}%
  \tikzmark{endquote}\tikzmark{beginquote}\highlight{#4}%
}

\newcommand{\curvearrow}[1]{\ooalign{\kern2pt \ensuremath{#1}\cr\hidewidth\raise.6ex\hbox{$\curvearrowleft$}\hidewidth}}

\newcommand{\curvearrowbelow}[1]{\ooalign{\kern-2pt \ensuremath{#1}\cr\hidewidth\raise-.6ex\hbox{\rotatebox[origin=c]{180}{$\curvearrowleft$}}\hidewidth}}

\newcommand{\circlearrows}{\ooalign{\kern-2pt \ensuremath{\ooalign{\kern2pt \ensuremath{\phantom{a}}\cr\hidewidth\raise.6ex\hbox{$\curvearrowleft$}\hidewidth}}\cr\hidewidth\raise-.6ex\hbox{\rotatebox[origin=c]{180}{$\curvearrowleft$}}\hidewidth}}

\newcommand{\logo}{\scalebox{0.8}{\raisebox{3pt}{\circlearrows{}}}\hspace{2pt}}

\title{\logo{} ReBPE: Iteratively Improving the Internal Structure \\of a Structured Tokeniser by Mining its Internal Structure}
\author{
    Thomas Bauwens \and Miryam de Lhoneux \\ 
    \vspace{-0.9em} \\
    \lagom, Department\ of Computer Science, KU Leuven \\
    \texttt{firstname.lastname@kuleuven.be}
}

\begin{document}
    \maketitle
    \frenchspacing
    \begin{abstract}
        Recent work has explored pruning merges from BPE subword tokenisers using corpus data as a signal for which merges to prune. 
We argue that because a BPE tokeniser contains a rich data structure on top of its vocabulary set, this in itself can be used as a guide to modify its merges such that segmentations become more desirable.
We apply this argument to one of those pruning algorithms, BPE-knockout \citep{bauwens_bpe-knockout_2024}, by introducing a new \emph{reification} step that suggests new merges by inspecting the effects left by pruning. By alternating both processes iteratively until convergence, we get a new BPE tokeniser, \textbf{ReBPE}, which outperforms the original BPE-knockout algorithm on morphological alignment in all 14 languages tested by over 11\% $F_1$ on average.

    \end{abstract}

    \section{Introduction}\label{sec:intro}
Various algorithms exist to train subword tokenisers, which are mappings from the infinite space of input texts encountered by a language model to sequences of units (\emph{tokens}) taken from a finite set (\emph{vocabulary}) of possible units (\emph{types}).

Some of those algorithms need little more than the vocabulary itself to segment text; for example, a ULM tokeniser \citep{kudo_subword_2018} consists of a flat set of vocabulary types with associated unigram probabilities. Others have more structure, and contain rich information about how types relate to each other: in a BPE tokeniser \citep{sennrich_neural_2016}, every type that isn't a character is linked to two other types that were concatenated to construct it. In a Morfessor tokeniser \citep{creutz_unsupervised_2007}, the same relationships hold, except they are constructed top-down, splitting rather than merging.

\begin{figure}[!t]
	\centering
	\begin{subfigure}{\linewidth}
		\centering
		\includegraphics[width=0.95\linewidth,trim={1.75em 0 1.75em 0.75em},clip]{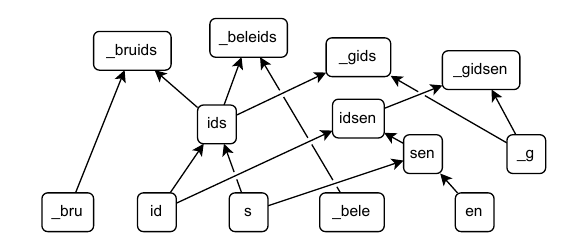}
		\vspace{-0.8em}
		\caption{BPE}
	\end{subfigure}
	\begin{subfigure}{\linewidth}
		\centering
		\vspace{-0.1em}
		\includegraphics[width=0.95\linewidth,trim={1.75em 0 1.75em 0},clip]{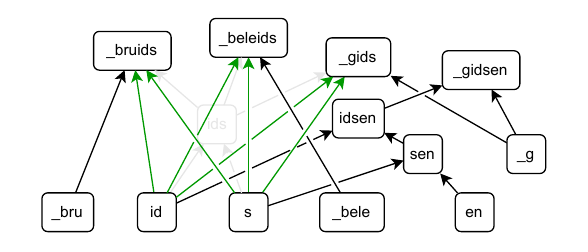}
		\vspace{-0.8em}
		\caption{+ knockout ($\Rightarrow$ BPE-knockout)}
		\label{fig:knockout}
	\end{subfigure}
	\begin{subfigure}{\linewidth}
		\centering
		\vspace{-0.1em}
		\includegraphics[width=0.95\linewidth,trim={1.75em 0 1.75em 0},clip]{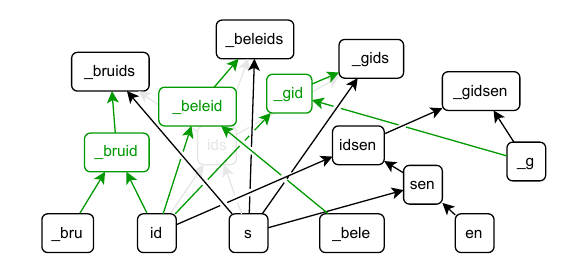}
		\vspace{-0.8em}
		\caption{+ knockout + reify ($\Rightarrow$ ReBPE limited to 1 iteration)}
		\label{fig:knockout-reify}
	\end{subfigure}
	\begin{subfigure}{\linewidth}
		\centering
		\vspace{-0.3em}
		\includegraphics[width=0.95\linewidth,trim={1.75em 0 1.75em 0},clip]{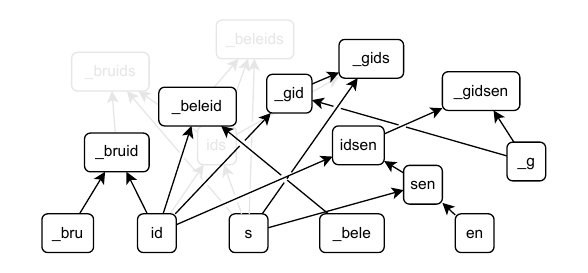}
		\vspace{-0.8em}
		\caption{+ knockout + reify + knockout}
		\label{fig:knockout-reify-knockout}
	\end{subfigure}
	\caption{Application of 1.5 iterations of ReBPE to an example BPE merge graph in Dutch. If knockout would be run directly after case (b), the types \listindex{\exsow{bru, id, s}} and \listindex{\exsow{bele, id, s}} would just become fully unrelated.}
	\vspace{-1.3em}
\end{figure}

It's not obvious that all such structural information is recruited by the tokeniser, despite its existence. For example, even though BPE segments text by building trees of tokens, the knowledge learnt during vocabularisation forms a graph, not a tree \citep{bauwens_bpe-knockout_2024}: if a type is a parent to multiple other types -- e.g.\ two compounds formed from the same stem -- then those types are "half-siblings" of each other, which is not exploited during segmentation. This suggests that rather than using external data, refining a tokeniser's segmentations may be possible just by getting inspiration from its own, current structure.



A handful of works (compared in \autoref{sec:literature}) have explored modifying the structure of the BPE tokeniser using corpus data. They all remove types. All but one of them target the relatively few "scaffold" types in the vocabulary, i.e.\ meaningless types formed by the BPE vocabulariser merely as stepping stones to build up larger types, rarely occurring themselves. They mark these by thresholding types' corpus frequency in some way, and break them down at some point in BPE's merge process. 

BPE-knockout \citep{bauwens_bpe-knockout_2024} is the one exception which marks a much\footnote{To illustrate: according to the respective appendices of \citet{bauwens_bpe-knockout_2024} and \citet{chizhov_bpe_2024}, in a 32ki vocabulary, BPE-knockout\textsubscript{0.5} eliminates over 4400 types, whilst PickyBPE\textsubscript{0.9} eliminates under 700, more than 6$\times$ fewer.} broader range of types by judging the merges that create them instead. Pair merges $(x,y)$ that too often violate token boundary constraints demonstrated implicitly by a corpus of desirable segmentations get permanently removed from the tokeniser. To keep children $(xy,z)$ of removed types accessible, their merges integrate the removed merge and become "tuple merges" $(x,y,z)$. In effect, knocked-out types can no longer appear \emph{unless immediately} merged into an even bigger type.

As pointed out by the authors in their limitations section, the algorithm may not quite achieve what it purports to. They raise the example of a Dutch modifier \ex{bruids}, consisting of \ex{bruid} ("bride") and a possessive \ex{s}, used in compounds such as \ex{bruidsjurk} ("wedding dress", lit.\ "dress [\ex{jurk}] of [\ex{s}] a bride [\ex{bruid}]"). With morphological alignment as the desirability constraint, BPE-knockout discovers that the \ex{d} should not stick to the \ex{s}, for which apparently the merge \ex{id+s}$\to$\ex{ids} is to blame. \ex{ids} is knocked out (see \autoref{fig:knockout}), and its merge is absorbed into merges that formed its children, like \ex{g+id+s}$\to$\ex{gids} ("guide"). Yet, for the type \ex{bruids}, this is ineffectual: the \ex{d} still sticks to the \ex{s}, except now it is the triplet merge \ex{bru+id+s} that is to blame (originally \ex{bru+ids}) rather than the pair merge \ex{id+s}. Running knockout a second time to detect and eliminate the triplet \ex{bru+id+s} is also unproductive, because this loses the useful link between \ex{bru} and \ex{id}.

Given the token sequence \listindex{\ex{bru, id, s}}, the most desirable scenario would be to have a pair merge \ex{bru+id} apply and nothing else, to end up with \listindex{\ex{bruid, s}}. We can achieve the "nothing else" using knockout: if we first apply \ex{bru+id} to the triplet merge \ex{bru+id+s} (\autoref{fig:knockout-reify}) and do the same in any input sequence, it becomes a merge \ex{bruid+s} which, when knocked out (\autoref{fig:knockout-reify-knockout}), leaves the token \ex{bruid} behind exactly as desired.

In other words, \emph{tuple merges in a BPE-knockout tokeniser suggest merges that could improve the merges in that same tokeniser}, rather than needing corpus data to suggest those new merges.

Based on the above, in this paper, we:
\begin{itemize}
    \item define a new procedure, \emph{reification}, that mines tuple merges for new binary merges to add to a BPE-knockout tokeniser;
    \item apply this iteratively in a new vocabularisation algorithm, \emph{reifying BPE} (\textbf{ReBPE}), which alternates between knockout to remove merges and reification to contrive new merges to try;
    \item show that ReBPE adheres more to morphology than applying only BPE-knockout.
\end{itemize}


    \section{Related Work}\label{sec:literature}
\subsection{Removing types from a BPE tokeniser}
Four different algorithms have been published to remove a set of types marked as undesirable from a BPE tokeniser's output. Two of them modify the structure of the BPE tokeniser to accomplish this.


\paragraph{BPE-knockout} \citet{bauwens_bpe-knockout_2024} proposed bypassing undesirable types in the BPE merge graph, as discussed in \autoref{sec:intro}. Such types can then no longer appear as a token in the output, and the tokens they were built from either stay unmerged, get picked up separately by merges with the surrounding tokens, or get used simultaneously by a tuple merge. Given a corpus where words are split desirably, a type is marked when its merge is responsible for crossing such a split the majority of the time it is applied. \citeauthor{chizhov_bpe_2024} and \citeauthor{lian_scaffold-bpe_2025} allege that this semi-supervision is restricted to morphological data and synthetic languages respectively, yet \emph{any} segmentation constraint could be absorbed by BPE-knockout, including Chinese word boundaries or another tokeniser's output.\footnote{\citeauthor{chizhov_bpe_2024} also claim that BPE-knockout's purpose is to remove scaffold tokens, but \citeauthor{bauwens_bpe-knockout_2024} point out exactly as a limitation that it \emph{doesn't} do so, since scaffolding that builds up a morpheme doesn't itself violate a morpheme boundary and is thus its merges aren't detected.}


\begin{figure*}
	\centering
	\resizebox{0.725\linewidth}{!}{
\begin{tikzpicture}[
  >=Stealth,
  every node/.style={font=\small},
  brace/.style={decorate, decoration={brace, amplitude=6pt, mirror}}
]

\def\bracegap{0.28}     
\def\arrowtop{0.50}     
\def\arrowbottom{1.30}  
\def\segmenttexty{1.05} 
\def\labely{0.3}        

\coordinate (L) at (0,0);
\coordinate (R) at (10,0);

\draw[->] (L) -- (R);

\path (L) -- (R)
  coordinate[pos=0.08] (T1)
  coordinate[pos=0.45] (T2) 
  coordinate[pos=0.55] (T3) 
  coordinate[pos=0.92] (T4);

\foreach \t in {T1,T2,T3,T4}{
  \draw (\t)+(0,0.15) -- + (0,-0.15);
}

\node (Vocab) at ($ (T1)!0.5!(T2) + (0,\labely) $) {\scshape vocabularisation};
\node (Segm)  at ($ (T3)!0.5!(T4) + (0,\labely) $) {\scshape segmentation};

\coordinate (ArrowBase) at ($ (T2) + (0,-\arrowbottom) $);
\coordinate (ArrowTip)  at ($ (T2) + (0,-\arrowtop) $);
\draw[->] (ArrowBase) -- (ArrowTip);
\node[below=0.05 of ArrowBase] (LearnXY) {%
  \begin{tabular}{l}
    learn BPE-knockout\\
    learn TrimmedBPE
  \end{tabular}
};

\draw[brace] ($ (T1) + (0,-\bracegap) $) -- ($ (T2) + (0,-\bracegap) $);
\node at ($ (T1)!0.5!(T2) + (0,-\segmenttexty) $) {%
  \begin{tabular}{l}
    learn PickyBPE\\
    learn ScaffoldBPE
  \end{tabular}
};

\draw[brace] ($ (T3) + (0,-\bracegap) $) -- ($ (T4) + (0,-\bracegap) $);
\node at ($ (T3)!0.5!(T4) + (0,-\segmenttexty) $) {%
  \begin{tabular}{l}
    apply PickyBPE\\
    apply BPE-knockout
  \end{tabular}
};

\coordinate (ArrowBase2) at ($ (T4) + (0,-\arrowbottom) $);
\coordinate (ArrowTip2)  at ($ (T4) + (0,-\arrowtop) $);
\draw[->] (ArrowBase2) -- (ArrowTip2);
\node[below=0.05 of ArrowBase2] (applyAB) {%
  \begin{tabular}{l}
    apply ScaffoldBPE\\
    apply TrimmedBPE
  \end{tabular}
};

\coordinate (ArrowBase0) at ($ (T1) + (0,-\arrowbottom) $);
\coordinate (ArrowTip0)  at ($ (T1) + (0,-\arrowtop) $);
\draw[->] (ArrowBase0) -- (ArrowTip0);
\node[below=0.05 of ArrowBase0] (setup) {%
  \begin{tabular}{c}
    apply preprocessing
  \end{tabular}
};

\end{tikzpicture}}
	\caption{Lifecycle of a BPE tokeniser, and when various algorithms in the literature operate.}
	\label{fig:literature}
\end{figure*}
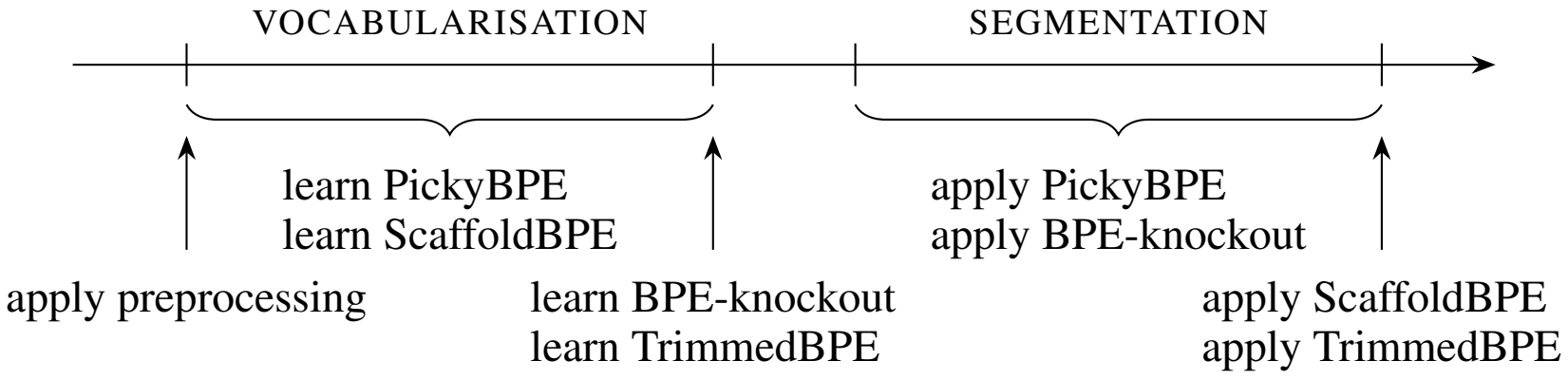

\paragraph{TrimmedBPE} \citet{cognetta_analysis_2024} also propose to first train a BPE tokeniser as usual, and then apply it to a secondary corpus to mark types to remove. Unlike BPE-knockout, their criterion is instead that a type's absolute frequency doesn't exceed a set threshold. They do not modify the merge list; instead, at segmentation time, they first apply the original BPE tokeniser, and then, for each of the marked tokens among the resulting segmentation, apply a \emph{recursive decomposition} function that walks back down the merge tree to find the largest tokens that are not marked.


\paragraph{ScaffoldBPE} \citet{lian_scaffold-bpe_2025} also propose applying recursive decomposition at segmentation time, but they mark types differently. As usual, during each iteration of BPE vocabularisation, the most frequent adjacent pair of types in the training corpus is merged into a new type, until some stopping condition (e.g.\ a desired vocabulary size) is reached. Let $f$ measure frequencies in the corpus after a merge $(x,y)$ takes place. ScaffoldBPE first finds the next pair $(a,b)$ to be merged, and checks whether the frequency of the parents of the previous merge, $x$ and $y$, was depleted so much by it that now $f(x) \leq f(a,b)$ and/or $f(y) \leq f(a,b)$. They are marked accordingly.

\paragraph{PickyBPE} \citet{chizhov_bpe_2024} also propose marking types during vocabularisation, but using $\lambda\cdot f(xy)$, $\lambda\in[0,1]$, rather than $f(a,b)$, as shown in \autoref{apx:proof:pickybpe}. The presence of the hyperparameter is contentious: they criticise \citet{cognetta_analysis_2024}'s absolute threshold for being corpus-dependent, but are in turn criticised by \citet{lian_scaffold-bpe_2025} for having to tune a hyperparameter at all (and indeed, no universally superior $\lambda$ was found). The biggest difference with ScaffoldBPE is that PickyBPE doesn't use marking for recursive decomposition: instead, it generalises BPE's merge list to an "event list" containing merge events $(ab,cd)\to abcd$ and split events $ab \to (a,b)$, recorded right after each merge for either or both of its parent types, if marked.

\subsection{Adding types to a BPE tokeniser}
To our knowledge, only one paper has attempted adding subword types to a BPE tokeniser that has already undergone vocabularisation, at least without jettisoning the merge list altogether: \citet{delobelle_robbert-2022_2022} use a domain-adapted BPE tokeniser as their source of new merges, appending its merges to the end of the merge list of an old BPE tokeniser. Problematically, there is no guarantee that such new merges will ever be used, and \citet{bauwens_bpe-knockout_2023} proved that applying the combined BPE tokeniser \emph{to its own vocabulary} would sometimes result in sequences of more than one token.


    \section{ReBPE}\label{sec:solution}
We now give the outline for an iterative algorithm to apply to an existing BPE tokeniser to make it align more with a corpus $\D$ of desirable segmentations. Each iteration, it applies BPE-knockout, repairs unforeseen damage done by doing so, and finds binary unexplored merges to add.

\subsection{Reparation}\label{subsec:repair}
In \autoref{apx:proof:scenarios}, we prove that there exist BPE tokeniser structures in which a tuple merge created by BPE-knockout is impossible to apply, even though the purpose of tuple merges was precisely to not lose a knocked-out type's descendants.

To unblock a tuple merge $(x_1,x_2,x_3,\hdots) \to s$, with rank $r$, we first apply merges $1$ to $r-1$ to the string $s$ to get a new token sequence \listindex{$y_1, y_2, \hdots$}. Then, in the merge list, we replace the old merge by $(y_1,y_2,\hdots) \to s$. \autoref{algo:reify} shows this in blue.

\subsection{Reification}
Once all tuple merges (from having applied BPE-knockout first) are repaired, they are up for consideration during a second round of BPE-knockout blame computation. Now, a problem occurs that didn't in the first round: a tuple merge of $n$ tokens, of the form $(a,b,c,d,\hdots)$, contracts $n-1$ token boundaries, rather than just 1. That means, in the worst case, $n-2$ justifiable token contractions can be lost due to 1 with high blame.

To reduce the risk of this happening, we should reduce how many tokens each tuple merge contains. Thus, we should merge as many token pairs as possible inside tuple merges, so that the specific blameworthy pair(s) don't affect the rest. We can turn merges of the form $(a,b,c,d,e,f,\hdots) \to s$ into $(ab,cd,e\!f,\hdots) \to s$ for this purpose by inserting binary merges right in front of the tuples.

\autoref{algo:reify} shows the discovery of these binary merges in red, and their insertion -- \emph{reification} -- in green. Whether these binary merges should be able to expand the vocabulary, is up to configuration.

\subsection{Iteration}
Since neither reparation nor reification are guaranteed to produce desirable merges, knockout should be run on the resulting tokeniser. To guarantee that iterating these three steps eventually makes the BPE graph converge, it suffices to disallow reification from forming merges that were knocked out.

The start and end of the entire iterative process is necessarily a round of knockout, because reification cannot be done without the presence of tuple merges, whilst not doing knockout at the end would leave the latest new merges unvetted.

\subsection{Annealing}
The algorithms in \autoref{sec:literature} for pruning scaffold types are all based on the observable drop in frequency once a scaffold type \emph{is} consumed in a merge. What they don't detect are meaningless types that \emph{would} be consumed by such a merge \emph{if} the vocabulary were bigger: e.g., the 8ki PickyBPE\textsubscript{0.9} tokeniser of \citet{chizhov_bpe_2024} still contains the type \exsow{Afric} because the vocabulariser never got to \exsow{Africa}.

To find the merges that would have been formed from scaffolding, we can use the complement of the blame metric used by BPE-knockout: rather than finding existing merges that cross given boundaries as much as possible, we look for non-existing merges that cross given boundaries as little as possible (e.g.\ \exsow{Afric+a}). These are guaranteed not to need knockout afterwards, and  are intended to boost split precision rather than split recall. We call this extra technique for adding merges \emph{annealing}.



Since \citet{bauwens_bpe-knockout_2024} showed that knockout lengthens token sequences, annealing (at least with binary merges) is best done even before the first round of knockout. 

We use the name \emph{ReBPE} to refer to the full BPE post-processing procedure described above (and summarised in \autoref{algo:iteration}) with annealing, knockout, reparation and reification.

    \section{Experiments}
We now train BPE tokenisers in 14 different European languages, and use ReBPE to let them absorb boundaries prescribed by a reference dataset of morphological segmentations.

\paragraph{Corpora} We combine Fineweb \citep{penedo2024finewebdatasetsdecantingweb} and Fineweb-2 \citep{penedo2025fineweb2pipelinescale} to train one BPE tokeniser for each language\footnote{We interleave the corpora for Serbian, Croatian and Bosnian, all standard varieties of the nameless pluricentric South Slavic language whose varieties are united by their separate standardisations based on the Štokavian dialect \citep{sussex_slavic_2006}, and refer to this corpus as "S/C/B".} we have a reference for, across the equivalent of 30 million English examples (details about sizes in \autoref{apx:setup}).

\paragraph{Reference} We use the morphological reference segmentations of both inflections and derivations in MorphyNet \citep{batsuren-etal-2021-morphynet}. We follow the standard practice of considering tokenisation as a binary classification problem of split positions as per \citet{kurimo_unsupervised_2006}, and measure precision, recall and $F_1$ micro-averaged across the unique words in the reference. As argued by \citeauthor{bauwens_bpe-knockout_2024}, since the goal here is precisely to memorise the data used for post-processing, we do not do any holdout (i.e.\ the references used to inform knockout are also those used for evaluation). We do limit the dataset size (at most 250 000 examples per language, which the majority of MorphyNet supports) because otherwise more memorisation pressure is put on some tokenisers despite the same initial finite memory capacity of $|V| =$ 32ki.

\paragraph{Hyperparameters} We create one BPE tokeniser with $|V|=2^{15} = 32$ki on each of the 14 Fineweb corpora. We use the same preprocessor for each of these, and use it for both vocabularisation and segmentation. Details are again in \autoref{apx:setup}. 

\paragraph{Software} For both BPE vocabularisation and morphological evaluation, we use the \textsl{Tokeniser Toolkit (TkTkT)} \citep{bauwens_tktkt_2025} Python package.

    \begin{table*}[t]
	\centering
	\scalebox{0.75}{
		\begin{tabular}{l||cccccccccccc}
	& \multicolumn{3}{c|}{$|V|$}                                                      & \multicolumn{3}{c|}{Pr}                                                                                & \multicolumn{3}{c|}{Re}                                                                                & \multicolumn{3}{c}{$F_1$}                                                        \\
	& BPE                        & BPE-k         & \multicolumn{1}{c|}{ReBPE}         & BPE                       & BPE-k                     & \multicolumn{1}{c|}{ReBPE}                     & BPE                       & BPE-k                     & \multicolumn{1}{c|}{ReBPE}                     & BPE                       & BPE-k                     & ReBPE                    \\\hhline{*{13}{=}}
	Catalan      & $\num{32768}$              & $\num{29485}$ & \multicolumn{1}{c|}{$\num{34653}$} & \tgrad[0][50][100]{21.70} & \tgrad[0][50][100]{42.69} & \multicolumn{1}{c|}{\tgrad[0][50][100]{61.49}} & \tgrad[0][50][100]{24.64} & \tgrad[0][50][100]{67.84} & \multicolumn{1}{c|}{\tgrad[0][50][100]{71.11}} & \tgrad[0][50][100]{23.07} & \tgrad[0][50][100]{52.40} & \tgrad[0][50][100]{65.95}\\
	Czech        & $\num{32768}$              & $\num{30844}$ & \multicolumn{1}{c|}{$\num{45925}$} & \tgrad[0][50][100]{8.61}  & \tgrad[0][50][100]{25.12} & \multicolumn{1}{c|}{\tgrad[0][50][100]{36.80}} & \tgrad[0][50][100]{14.08} & \tgrad[0][50][100]{50.62} & \multicolumn{1}{c|}{\tgrad[0][50][100]{56.92}} & \tgrad[0][50][100]{10.68} & \tgrad[0][50][100]{33.58} & \tgrad[0][50][100]{44.70}\\
	English      & $\num{32768}$              & $\num{30348}$ & \multicolumn{1}{c|}{$\num{44508}$} & \tgrad[0][50][100]{14.21} & \tgrad[0][50][100]{28.22} & \multicolumn{1}{c|}{\tgrad[0][50][100]{36.12}} & \tgrad[0][50][100]{29.99} & \tgrad[0][50][100]{71.67} & \multicolumn{1}{c|}{\tgrad[0][50][100]{70.92}} & \tgrad[0][50][100]{19.29} & \tgrad[0][50][100]{40.50} & \tgrad[0][50][100]{47.86}\\
	Finnish      & $\num{32768}$              & $\num{31526}$ & \multicolumn{1}{c|}{$\num{48535}$} & \tgrad[0][50][100]{10.94} & \tgrad[0][50][100]{20.46} & \multicolumn{1}{c|}{\tgrad[0][50][100]{28.21}} & \tgrad[0][50][100]{22.29} & \tgrad[0][50][100]{46.66} & \multicolumn{1}{c|}{\tgrad[0][50][100]{48.90}} & \tgrad[0][50][100]{14.67} & \tgrad[0][50][100]{28.45} & \tgrad[0][50][100]{35.78}\\
	French       & $\num{32768}$              & $\num{29956}$ & \multicolumn{1}{c|}{$\num{43252}$} & \tgrad[0][50][100]{19.02} & \tgrad[0][50][100]{29.66} & \multicolumn{1}{c|}{\tgrad[0][50][100]{45.19}} & \tgrad[0][50][100]{36.41} & \tgrad[0][50][100]{63.49} & \multicolumn{1}{c|}{\tgrad[0][50][100]{64.29}} & \tgrad[0][50][100]{24.99} & \tgrad[0][50][100]{40.43} & \tgrad[0][50][100]{53.07}\\
	German       & $\num{32768}$              & $\num{30803}$ & \multicolumn{1}{c|}{$\num{47570}$} & \tgrad[0][50][100]{11.90} & \tgrad[0][50][100]{18.97} & \multicolumn{1}{c|}{\tgrad[0][50][100]{25.68}} & \tgrad[0][50][100]{29.81} & \tgrad[0][50][100]{51.62} & \multicolumn{1}{c|}{\tgrad[0][50][100]{51.71}} & \tgrad[0][50][100]{17.01} & \tgrad[0][50][100]{27.75} & \tgrad[0][50][100]{34.31}\\
	Hungarian    & $\num{32768}$              & $\num{29968}$ & \multicolumn{1}{c|}{$\num{45761}$} & \tgrad[0][50][100]{33.81} & \tgrad[0][50][100]{44.86} & \multicolumn{1}{c|}{\tgrad[0][50][100]{64.57}} & \tgrad[0][50][100]{56.16} & \tgrad[0][50][100]{84.76} & \multicolumn{1}{c|}{\tgrad[0][50][100]{86.26}} & \tgrad[0][50][100]{42.21} & \tgrad[0][50][100]{58.67} & \tgrad[0][50][100]{73.85}\\
	Italian      & $\num{32768}$              & $\num{31641}$ & \multicolumn{1}{c|}{$\num{48957}$} & \tgrad[0][50][100]{8.90}  & \tgrad[0][50][100]{18.87} & \multicolumn{1}{c|}{\tgrad[0][50][100]{29.12}} & \tgrad[0][50][100]{16.56} & \tgrad[0][50][100]{40.03} & \multicolumn{1}{c|}{\tgrad[0][50][100]{40.43}} & \tgrad[0][50][100]{11.58} & \tgrad[0][50][100]{25.65} & \tgrad[0][50][100]{33.86}\\
	Polish       & $\num{32768}$              & $\num{31424}$ & \multicolumn{1}{c|}{$\num{38876}$} & \tgrad[0][50][100]{14.77} & \tgrad[0][50][100]{27.40} & \multicolumn{1}{c|}{\tgrad[0][50][100]{35.83}} & \tgrad[0][50][100]{26.15} & \tgrad[0][50][100]{57.56} & \multicolumn{1}{c|}{\tgrad[0][50][100]{59.97}} & \tgrad[0][50][100]{18.88} & \tgrad[0][50][100]{37.13} & \tgrad[0][50][100]{44.86}\\
	Portuguese   & $\num{32768}$              & $\num{29595}$ & \multicolumn{1}{c|}{$\num{42082}$} & \tgrad[0][50][100]{17.97} & \tgrad[0][50][100]{32.36} & \multicolumn{1}{c|}{\tgrad[0][50][100]{53.26}} & \tgrad[0][50][100]{31.15} & \tgrad[0][50][100]{64.90} & \multicolumn{1}{c|}{\tgrad[0][50][100]{66.79}} & \tgrad[0][50][100]{22.79} & \tgrad[0][50][100]{43.19} & \tgrad[0][50][100]{59.26}\\
	Russian      & $\num{32768}$              & $\num{31719}$ & \multicolumn{1}{c|}{$\num{48099}$} & \tgrad[0][50][100]{15.31} & \tgrad[0][50][100]{28.92} & \multicolumn{1}{c|}{\tgrad[0][50][100]{49.40}} & \tgrad[0][50][100]{18.45} & \tgrad[0][50][100]{43.76} & \multicolumn{1}{c|}{\tgrad[0][50][100]{57.95}} & \tgrad[0][50][100]{16.74} & \tgrad[0][50][100]{34.82} & \tgrad[0][50][100]{53.34}\\
	S/C/B        & $\num{32768}$              & $\num{31843}$ & \multicolumn{1}{c|}{$\num{34265}$} & \tgrad[0][50][100]{18.16} & \tgrad[0][50][100]{39.57} & \multicolumn{1}{c|}{\tgrad[0][50][100]{48.12}} & \tgrad[0][50][100]{22.11} & \tgrad[0][50][100]{63.96} & \multicolumn{1}{c|}{\tgrad[0][50][100]{75.00}} & \tgrad[0][50][100]{19.94} & \tgrad[0][50][100]{48.90} & \tgrad[0][50][100]{58.63}\\
	Spanish      & $\num{32768}$              & $\num{30772}$ & \multicolumn{1}{c|}{$\num{47368}$} & \tgrad[0][50][100]{28.95} & \tgrad[0][50][100]{39.37} & \multicolumn{1}{c|}{\tgrad[0][50][100]{57.58}} & \tgrad[0][50][100]{42.92} & \tgrad[0][50][100]{67.92} & \multicolumn{1}{c|}{\tgrad[0][50][100]{68.30}} & \tgrad[0][50][100]{34.58} & \tgrad[0][50][100]{49.85} & \tgrad[0][50][100]{62.48}\\
	Swedish      & $\num{32768}$              & $\num{30118}$ & \multicolumn{1}{c|}{$\num{38169}$} & \tgrad[0][50][100]{21.71} & \tgrad[0][50][100]{45.69} & \multicolumn{1}{c|}{\tgrad[0][50][100]{61.68}} & \tgrad[0][50][100]{26.41} & \tgrad[0][50][100]{77.00} & \multicolumn{1}{c|}{\tgrad[0][50][100]{79.66}} & \tgrad[0][50][100]{23.83} & \tgrad[0][50][100]{57.35} & \tgrad[0][50][100]{69.53}\\ \hline 
	\hfill\textsl{Avg.\ diff.} &                            & $\num{-2051}$ & \multicolumn{1}{c|}{+$\num{10662}$} &                           & \tgrad[-40][0][+40]{+14.01} & \multicolumn{1}{c|}{\tgrad[-40][0][+40]{+27.65}} &                           & \tgrad[-40][0][+40]{+32.47} & \multicolumn{1}{c|}{\tgrad[-40][0][+40]{+35.79}} &                           & \tgrad[-40][0][+40]{+19.88} & \tgrad[-40][0][+40]{+31.23}
\end{tabular}

	}
	\caption{Vocabulary sizes and micro-averaged morphological alignment of 32ki BPE tokenisers and their derived BPE-knockout and ReBPE tokenisers across MorphyNet. The last row shows the average increase relative to BPE.}
	\label{tab:final}
\end{table*}

\vspace{-1em}
\section{Results}
\vspace{-0.5em}
\subsection{Main}
\autoref{tab:final} shows the experimental results. As hypothesised, ReBPE outperforms BPE-knockout across all 14 languages and metrics (except English Re, -0.75\%), by an absolute +7\% to +18\% in $F_1$ score and over +11\% on average. In half of all languages, precision jumps by at least +15\%, with Portuguese at just under +20\%. 
Recall jumps notably for the S/C/B corpus, by +11\%. 
Russian sees big gains in all three metrics (+21\% Pr, +14\% Re, +19\% $F_1$). On average, ReBPE's improvements upon BPE-knockout do cost 12 000 extra types.\footnote{This is due entirely to annealing, see the ablations.}

\subsection{Ablations}
We study the evolution of the tokenisers throughout the ReBPE iterations, and ablate repar-/reification (hereafter "reify") and annealing. We give a short overview of takeaways here; for numbers, see \autoref{apx:diagnostics}.

Reifying without first annealing leads to a net loss in $|V|$ for all but one tokeniser (see \autoref{tab:vocab-sizes}), so the +10k in \autoref{tab:final} comes from annealing. Reification modifies merges much more than it creates new types (see \autoref{fig:modifications}), and in the first iteration it even modifies more merges than knockout removes.

Reifying consistently causes a drop in $F_1$ right after due to worse recall, yet the knockout step that follows makes up for that entire drop \emph{and} surpasses the gains knockout can achieve without reifying (see \autoref{tab:results-per-iteration}). Initialising the tokeniser with annealing exacerbates the drop, but the rise even more.

Finally, successive iterations of knockout mainly target merges shaped previously by knockout, rather than by reification (see \autoref{fig:merge-explanations}). The majority of languages show a lot of reparation (\autoref{subsec:repair}) of BPE-knockout's tuple merges, indicating high competition for tokens between merges (i.e.: if a token is no longer consumed by a merge to its left/right, a merge to its right/left eagerly awaits, which corresponds to scenario \textbf{2b} of \autoref{apx:proof:scenarios}). The S/C/B language and Polish both seem to have very little of suchlike competition, but they also have unusually small MorphyNet datasets.

    \iftoggle{anonymised}{}{
        \newcommand{\urlvignette}[2]{\\\hspace*{1em}\scalebox{0.9}{\href{#2}{\texttt{#1}}.}\\}
\newcommand{\packagename}[1]{\textbf{#1}}
\section{Releases}\label{sec:releases}
An implementation of ReBPE was integrated into the \packagename{BPE-knockout} Python package
\urlvignette{github.com/bauwenst/BPE-knockout}{https://github.com/bauwenst/BPE-knockout}
for which the HuggingFace-compatible \packagename{Tokeniser Toolkit (\texttt{TkTkT})} package provides easy access:
\urlvignette{github.com/bauwenst/TkTkT}{https://github.com/bauwenst/TkTkT}
In addition, we release the \packagename{Morphological Decomposition and Segmentation Trove (\texttt{MoDeST})}, a toolkit for accessing datasets like MorphyNet through a universal object-oriented interface.
\urlvignette{github.com/bauwenst/MoDeST}{https://github.com/bauwenst/MoDeST}
All tables and graphs were generated by using the \packagename{Figures as Objects (\texttt{Fi\!ject})} Python package: 
\urlvignette{github.com/bauwenst/fiject}{https://github.com/bauwenst/fiject}
Lastly, the scripts needed to reproduce this paper are found at \scalebox{0.9}{\href{https://github.com/bauwenst/Experiments_ReBPE}{\texttt{https://github.com/\rlap{bauwenst/}}}} \\\scalebox{0.9}{\href{https://github.com/bauwenst/Experiments_ReBPE}{\texttt{Experiments\_ReBPE}}}.

    }
    \section{Conclusion}
In this paper, we prove that an existing algorithm for aligning BPE tokenisers with desirable segmentations -- BPE-knockout -- does not work as intended in several ways. We propose refining it iteratively using three new mechanisms (reparation, reification, and annealing) and show that this causes Pareto-better morphological alignment $F_1$ (with +11\% on average) in 14 European languages.

    \newpage
    \section*{Limitations}
\paragraph{Concatenativity} As noted in the introduction, the goal of reification is to allow applying BPE-knockout several times so that blame can ripple through the BPE graph without losing other useful connection between tokens in the process. Similarly, annealing tries to find useful connections between neighbouring tokens that stay preserved across knockout. However, if tokens are related to each other \emph{non-concatenatively}, neither of these mechanisms protect against BPE-knockout severing their connection. For example, the Arabic words for \ex{book} and \ex{books} are (transliterated) \ex{kitaab} and \ex{kutub} respectively, which follow the non-concatenative root template \ex{k$\cdot$t$\cdot$b}. A triplet merge \exsow{ku+tu+b} is doomed to be broken up further since it crosses two morpheme boundaries, despite being the only merge to keeping the three root characters together.

\paragraph{Vocabulary size} We used the conventional \citep{ding_call_2019} vocabulary size of 32ki for all tokenisers, but it is not obvious that (1) this number should still be in use today considering it originated in word-level language modelling, and that (2) it should be the same for every language considered.

\paragraph{Intrinsic vs.\ extrinsic} The central hypothesis underlying all research in tokeniser alignment, e.g.\ by \citet{hofmann_superbizarre_2021} and \citet{minixhofer_compoundpiece_2023} and \citet{bauwens_bpe-knockout_2024}, is that it is easier for a language model to learn a pattern optimised organically over time in a language than to learn to imitate a distortion pattern applied on top of the organic patterns by a (data-driven) tokeniser. These studies have found positive effects of (morphological) alignment on language models, so we can hypothesise that the same would hold for the present paper. However, we cannot be sure since we did not do any extrinsic evaluation.

\paragraph{Semi-supervision} Since ReBPE uses BPE-knockout internally, it requires a dataset of desirable segmentations. The algorithm doesn't require these to be morphologically inspired, but it requires more care than scraping and processing a fully unsupervised corpus.


    \iftoggle{anonymised}{}{

\section*{Acknowledgements}
TB is funded by a Bijzonder Onderzoeksfonds (BOF) internal fund at KU Leuven, namely the C1 project fund with reference C14/23/096.


    }

    \bibliographystyle{acl_natbib}
    \bibliography{bib/Masterthesis,bib/PhD,bib/extra}

    \cleardoublepage
    \appendix

    \section{Proofs}\label{apx:proofs}

\subsection{Inference scenarios of BPE-knockout}\label{apx:proof:scenarios}
We will use the Dutch example of "\ex{bruids-}" to illustrate the effect knockout can have on inference, depending on both which merge it is applied to and what the structure of the BPE merge graph looks like. In all scenarios, we assume: 
\begin{itemize}
    \item Before knockout, the BPE tokeniser turns the string $S_1\sigma =$ "\exsow{bruids}" into a single token \listindex{\exsow{bruids}}.
    \item After knockout, the unique merge that concatenated the \ex{d} to the \ex{s} is disabled (because the \ex{-s} is a genitive interfix). 
\end{itemize}
What we are interested in is whether all merges in the tokeniser keep being applied, whether $\sigma =$ "\ex{s}" can stay separated from $S_1 =$ "\exsow{bruid}" after knockout, and if so, whether $S_1$ and the standalone string $S_2 =$ "\exsow{bruid}" lead to the exact same tokens.

\subsubsection*{Scenario 1: Child knockout} 
If during the formation of the type \exsow{bruids} it was the last merge that concatenated the \ex{s} with the rest of the type, i.e.\ if its merge looks like $S_1 + \sigma$, then all merges that form $S_1$ must precede it:
\begin{mdframed}[backgroundcolor=black!5]
\begin{BVerbatim}
_ + b
_b + r
_br + u
_bru + i
_brui + d

_bruid + s  // knocked
\end{BVerbatim}
\end{mdframed}
This means that $S_1$ and $S_2$ are merged into the same token \listindex{\exsow{bruid}} in exactly the same way, and hence this token will be revealed when the last merge is disabled, leading to the segmentations $T(S_1\sigma) = \listindex{\exsow{bruid}, \ex{s}}$ and $T(S_2) = \listindex{\exsow{bruid}}$.

\subsubsection*{Scenario 2a: Parent knockout, triplet applies}
If scenario 1 does not hold, then the \ex{d} and \ex{s} were already concatenated at the time the final merge into \exsow{bruids} happened. Assume for the remaining scenarios that the final merge is \exsow{bru} + \ex{ids} as in the original paper. Now, either \ex{ids} was formed by the merge \ex{i + ds} or by \ex{id + s}. In scenario 2a and 2b, we assume the latter. This means \ex{id + s} will be knocked out and the final merge \exsow{bru + ids} will become a triplet merge \exsow{bru + id + s}.

Since \ex{ids} is used in the final merge, we know that the token \ex{id} will never interact with the characters of "\exsow{bru}" before \ex{id+s}. However, it could do so afterwards. In scenario 2a, we assume that this is \emph{not} the case. That is: the tokens \listindex{\ex{id,s}} go nowhere until it is time to apply the triplet.

\begin{mdframed}[backgroundcolor=black!5]
\begin{BVerbatim}
i + d
id + s  // knocked

_ + b
_b + r
_br + u

_bru + ids  // future triplet
\end{BVerbatim}
\end{mdframed}
This results in $T(S_1\sigma) =$ \listindex{\exsow{bruids}} and $T(S_2) =$ \listindex{\exsow{bru, id}}, which is undesirable because no tokens are shared and a morpheme boundary is crossed. The fact that a triplet applies can hence be a good thing (\exsow{g + id + s}) or a bad thing.

\paragraph{ReBPE} Given that the triplet applies, it may be considered for knockout. Here, the connection between \exsow{bru} and \ex{id} would then be lost just to get rid of the \ex{s}. ReBPE hence tries to add \exsow{bru+id} into the tokeniser and replaces the triplet merge with \exsow{bruid+s}, so that BPE-knockout's blame computation can discern which of the two is actually bad.

\subsubsection*{Scenario 2b: Parent knockout, triplet blocked}
There are many possible BPE tokenisers where between the soon-to-be knocked-out merge (\ex{id+s}) and the triplet merge (\exsow{bru+id+s}) there exists at least one merge which either applies
\begin{enumerate}
    \item[(i)] only to $S_2$ but not to $S_1\sigma$ before knockout, or
    \item[(ii)] only to $S_1\sigma$ but not $S_2$ after knockout.
\end{enumerate}

\paragraph{Case (i)} The cause of (i) is that $\sigma$ made a merge apply in $S_1\sigma$ that can't occur in $S_2$ (here, the merge \ex{id+s}), meaning $S_2$ has an extra token (\ex{id}) lying around that can be consumed another way. E.g.:

\begin{mdframed}[backgroundcolor=black!5]
\begin{BVerbatim}
_ + b
_b + r
_br + u

i + d
id + s      // knocked

_bru + id   // only in S2
_bru + ids  // future triplet
\end{BVerbatim}
\end{mdframed}
Here, when knockout happens, the \ex{id} is no longer yoinked away by \ex{s} in $S_1\sigma$, causing \exsow{bru+id} to apply to \emph{both} strings. Thus, when the triplet merge \exsow{bru+id+s} is reached, $T(S_1\sigma) =$ \listindex{\exsow{bruid, s}} and $T(S_2) =$ \listindex{\exsow{bruid}}, and therefore \emph{the triplet is never applied, and the type \exsow{bruids} can never be formed}. Notably, although there is a merge and a type in the tokeniser that can no longer occur, the two segmentations share a token, which we want.

Blocking a triplet cannot just be solved by merging some of its tokens beforehand, e.g.\ turning \exsow{bru+id+s} into \exsow{bruid+s} (or \exsow{bru+ids}, but that means merging \ex{id} with \ex{s}, which was blacklisted by knockout). Consider the following tokeniser:

\begin{mdframed}[backgroundcolor=black!5]
\begin{BVerbatim}
_ + b
_b + r
i + d

id + s      // knocked
u + id      // only in S2
_br + u

_bru + ids  // future triplet
\end{BVerbatim}
\end{mdframed}
Here, when the triplet is reached, again tokens are shared: $T(S_1\sigma) =$ \listindex{\exsow{br, uid, s}} and $T(S_2) =$ \listindex{\exsow{br, uid}}. So, if we want the triplet to apply, it would have to be \emph{replaced entirely} by \exsow{br+uid+s}.

\paragraph{Case (ii)} Whereas case (i) was caused by $\sigma$ being ignored after knockout, case (ii) is caused by $\sigma$ being recruited in a merge with a token that couldn't exist before, like \ex{uid+s}:

\begin{mdframed}[backgroundcolor=black!5]
\begin{BVerbatim}
_ + b
_b + r
i + d

id + s      // knocked
u + id      // in S1 & S2 after
uid + s     // only in S1 after
_br + uid

_br + u
_bru + ids  // future triplet
\end{BVerbatim}
\end{mdframed}
When the triplet is reached, $T(S_1\sigma) =$ \listindex{\exsow{br, uids}} and $T(S_2) =$ \listindex{\exsow{bruid}}. Now the tokens are no longer shared, but still, the triplet merge \exsow{bru+id+s} and its type \exsow{bruids} are unreachable.

\paragraph{ReBPE} All three tokenisers in scenario 2b have a triplet merge that is blocked from ever applying. To repair them, ReBPE applies merges to $S_1\sigma$ up to right before the triplet like above, and replaces the triplet by the actual token sequence encountered.

\subsubsection*{Scenario 3a \& 3b: Grandparent knockout}
Finally, if we instead assume that \ex{d + s} and \ex{i + ds} happen rather than \ex{i + d} and \ex{id + s}, then the merge to knock out becomes \ex{d + s} and the triplet merge is \ex{i + d + s}. Although this leaves the final merge \exsow{bru + ids} seemingly unchanged, blocking the triplet (covered in scenario 2b) makes \exsow{bru + ids} unreachable since it is downstream from \ex{i+d+s}:
\begin{mdframed}[backgroundcolor=black!5]
\begin{BVerbatim}
_ + b
_b + r
_br + u

d + s   // knocked
i + d   
i + ds  // future triplet

_bru + ids
\end{BVerbatim}
\end{mdframed}
After knockout, $T(S_1\sigma)=$ \listindex{\exsow{bru, id, s}} and $T(S_2)=$ \listindex{\exsow{bru, id}}. The triplet \ex{i + d + s} is never applied and neither is \exsow{bru+ids}. Compare this to:
\begin{mdframed}[backgroundcolor=black!5]
\begin{BVerbatim}
d + s   // knocked

_ + b
_b + r
_br + u

i + ds  // future triplet
i + d   

_bru + ids
\end{BVerbatim}
\end{mdframed}
Here, the triplet is successful, so its downstream type $T(S_1\sigma)=$ \listindex{\exsow{bruids}} can merge all the way, differing from $T(S_2)=$ \listindex{\exsow{bru, id}}.

\subsubsection*{Conclusion}
Above, we have shown that there are unintended consequences to relying on tuple merges (e.g.¸ triplets) after BPE-knockout. Except for the trivial case, the tokeniser exhibits two complementary behaviours which both defy expectations regarding its intended mechanism. In scenario 2a (noted in the original paper), the tokeniser applies the tuple merge, but for some types, this means that \emph{despite knocking out a bad merge between characters, they still end up merged} (\ex{ids} is no longer a type, yet \exsow{bruids} stays reachable). In scenario 2b, BPE-knockout's tuple merges -- intended to keep types in the vocabulary reachable even after losing a parent -- are \emph{blocked, and thus the vocabulary loses more types than were knocked out}. Finally, scenario 3 shows it \emph{cascade} to distant descendants. \qed

\subsection{ReBPE satisfies BPE's injective variant}
In proof A.1 by \citet{bauwens_bpe-knockout_2024}, it is shown for classical BPE that \textsl{"the same type can never be learnt by two different merges within the same vocabularisation phase"}. This then extends to inference, i.e.\ because only one merge will ever be learnt for the same type during training, only one merge will ever be applied to form that type during inference. This in turn naturally extends to BPE-knockout tokenisers, since their merges are a subset of a BPE tokeniser. 

We now alter this proof to show a stronger statement about inference, namely that \emph{identical tokens are merged by identical sequences of merges in any deterministic tokeniser with context-free merges}. ("Context-free" here means that deciding whether to apply a merge to a tuple of tokens is done purely based on what's \emph{in} the tuple, not what it's surrounded by.) In other words: \emph{even if} new merges are artificially injected into a BPE tokeniser such that the result of applying merges is no longer unique (e.g.\ having a tokeniser with merges \ex{a + bcd}, \ex{ab + cd}, and \ex{abc + d}, all resulting in the same type \ex{abcd}), each type will still have at most one merge that forms it, and all other merges with the same result will \emph{never} be applied despite the tokeniser checking for their applicability.

\begin{proof}
We approach this exactly like proof A.1. Assume that we have many different strings "$aSb$", "$cSd$", ... with $S,a,b,c,d\in \Sigma^*$, all containing the same substring "$S$". It is given that these are all merged into the same token $S$. The fact that these tokens contain exactly the same characters means that no characters were taken from the surrounding strings. Since BPE merges are context-free and no characters were included from the surrounding string, the merges inside this substring happened as if there was no context at all. That is: from BPE's perspective, when it operates on "$S$" in "$aSb$", "$cSd$", ..., it is as if it is operating on exactly the same string "$S$" with no context. And since BPE is deterministic, the same string is always merged the same way, hence \emph{no matter how many extra merges are added, and no matter how many tokens are merged by each merge}, there is only one merge that forms each type.
\end{proof}

Note that you \emph{can} change the merge tree of a type by moving merges around or inserting new merges, like ReBPE. What you \emph{cannot} do is create more than one pathway towards a single type.

\subsection{Moving merges can also block merges}
Rather than injecting new merges to fill tuple merges, it is also possible to move existing merges around. We will now prove that this can in turn block other merges.

Consider the BPE tokeniser with vocabulary $\{\ex{a, b, c, d, ab, abc, abcd, cd, bc, bcd}\}$ merged as
\begin{mdframed}[backgroundcolor=black!5]
\begin{BVerbatim}
a + b    // knocked
ab + c   // future triplet
abc + d

c + d
b + c    // future submerge
b + cd
\end{BVerbatim}
\end{mdframed}
Knocking out the type \ex{ab} gives
\begin{mdframed}[backgroundcolor=black!5]
\begin{BVerbatim}
a + b + c
abc + d

c + d
b + c
b + cd
\end{BVerbatim}
\end{mdframed}
We now want to turn the triplet merge back into a binary merge by adding the submerge \ex{b + c} before it. Since this is an existing merge in the tokeniser, we have to instead move merges around in order to make \ex{a + bc} an applicable merge. We have two options: firstly, we could delay the triplet so that it appears only once \ex{bc} has formed.
\begin{mdframed}[backgroundcolor=black!5]
\begin{BVerbatim}
abc + d  // blocked

c + d
b + c
a + bc   // moved
b + cd
\end{BVerbatim}
\end{mdframed}
This clearly makes the first merge impossible, because \ex{abc} is needed sooner than it is formed. Secondly, we could expedite the submerge so that it happens before the triplet:
\begin{mdframed}[backgroundcolor=black!5]
\begin{BVerbatim}
b + c  // moved
a + bc
abc + d

c + d
b + cd  // blocked
\end{BVerbatim}
\end{mdframed}
Here too, a merge is now blocked. The reason is that \ex{b + c} steals the \ex{c} necessary to apply \ex{c + d}. We could in turn expedite \ex{c + d}:
\begin{mdframed}[backgroundcolor=black!5]
\begin{BVerbatim}
c + d  // moved
b + c  // moved
a + bc
abc + d  // blocked

b + cd
\end{BVerbatim}
\end{mdframed}
... and now indeed, another merge is again blocked because \ex{c + d} steals the \ex{c} necessary for \ex{b + c}, the exact converse of the problem we just resolved.

\subsection{Relationship between ScaffoldBPE and PickyBPE criteria}\label{apx:proof:pickybpe}
Let $f'$ measure the frequency of types and pairs of types in a corpus before applying merge $(x,y)$, and let $f$ measure frequencies after doing so.

The criterion for marking a type $x$ as scaffolding in ScaffoldBPE is
\begin{equation}
    f(x) \leq f(a,b)
\end{equation}
where $(a,b)$ is the next pair to merge. This happens when $x$ has become so depleted due to the merge that it is, across all remaining pairs it appears in, less frequent than just one pair whose frequency is already below that of $(x,y)$. 

In PickyBPE, the criterion is
\begin{equation}
    \frac{f'(x,y)}{f'(x)} \geq \mathcal{T}
\end{equation}
for some $\mathcal{T}\in[0,1]$, and practically $\mathcal{T}\in[0.5,1]$. This happens when a large enough part of $x$'s occurrences before merging are actually next to $y$.

\subsubsection{PickyBPE as ScaffoldBPE}
Since ScaffoldBPE is phrased in terms of the present, we do the same for PickyBPE now.

Since $f(x) = f'(x) - f'(x,y)$, we can write
\begin{equation}\begin{aligned}
    \frac{f'(x,y)}{f'(x)} &\geq \mathcal{T} \\
    f'(x,y) &\geq \mathcal{T}\cdot f'(x) \\
          f'(x,y)  &\geq \mathcal{T}\cdot (f(x) + f'(x,y)) \\
    (1- \mathcal{T})\cdot f'(x,y)        &\geq \mathcal{T}\cdot f(x)
\end{aligned}\end{equation}
and thus
\begin{equation}
    f(x) \leq \frac{1-\mathcal{T}}{\mathcal{T}} \cdot f'(x,y) = \lambda \cdot f(xy)
\end{equation}
where $\lambda\in[0,1]$ assuming $\mathcal T\in[0.5,1]$.\qed

\subsubsection{ScaffoldBPE as PickyBPE}
Conversely, PickyBPE is phrased in terms of the past. We get
\begin{equation}\begin{aligned}
    f(x) &\leq f(a,b) \\
    f'(x) - f'(x,y) &\leq f(a,b) \\
    f'(x) - f(a,b) &\leq f'(x,y)
\end{aligned}
\end{equation}
and thus
\begin{equation}
    \frac{f'(x,y)}{f'(x)} \geq 1 - \frac{f(a,b)}{f'(x)} = \mathcal{T}(x,a,b)
\end{equation}
where $\mathcal{T}(x,a,b)\in[0,1]$ because of the transitivity of $f'(x) \geq f'(x,y) \geq f(a,b) > 0$. \qed
    \section{Experimental Setup}\label{apx:setup}
\subsection{Data processing}\label{apx:hp}
\paragraph{Matching sizes}
To match the "amount of language" we consider from each corpus, we first compute by which factor $c_i$ the amount of characters used in another language $i$ exceeds the amount used to express the same statements in English in the multi-parallel FLORES-200 corpus \citep{nllbteam2022languageleftbehindscaling}. Then, we measure the amount of characters $n$ in the first 30 million English Fineweb examples, and take from the other (non-parallel) corpora $i$ as many examples as needed to reach $n\times c_i$ characters. By using characters rather than e.g.\ bytes, we avoid any confounding artifacts introduced by an arbitrary choice of encoding algorithm (e.g.\ UTF-8) to needlessly serialise the given text to a format no human can read anyway.

\paragraph{String filtering ($\mathcal F_1$)}
Because BPE is (at least in this paper) applied within words independent of context, we convert each matched corpus into a word frequency list using a simple preprocessor:
\begin{enumerate}
    \item Apply NFKC normalisation.
    \item Split the result on punctuation, except for (1) hyphens and (2) apostrophes surrounded by only non-space. 
    \item Isolate groups of the same punctuation mark within the resulting strings that are pure punctuation.
    \item Split the resulting strings on whitespace without keeping the whitespace characters.
\end{enumerate}
The remaining strings are counted, and afterwards, all strings with a frequency under 5 are considered spurious and therefore removed. This cuts down on more than half of the words to store and preprocess whilst preserving well over 95\% of the data.

\paragraph{Character filtering ($\mathcal F_2$)} For training BPE, we use four nines of character coverage, i.e.\ 0.9999 of the non-unique characters in the corpus are preserved and the rest (starting with the least frequent characters) are replaced by \texttt{[UNK]}. We found 0.9999 to produce a good trade-off between capturing all the important characters (including punctuation) whilst avoiding thousands of emoji and foreign scripts -- despite Fineweb's supposed cleanliness. We ensure the ASCII range $\{33,...,122\}$ is in the vocabulary by adding any missing characters after character coverage.

\paragraph{Preprocessing} When preprocessing a word for vocabularisation or segmentation, a more elaborate pipeline is used:
\begin{enumerate}
    \item Apply NFKC normalisation.
    \item Split the result on punctuation, except for (1) hyphens and (2) apostrophes surrounded by only non-space. 
    \item Split the resulting strings on whitespace without keeping the whitespace characters.
    \item Split any English contractions off the resulting strings ('ve, 'll, ...) by explicitly matching against them.
    \item Find apostrophes surrounded by non-spaces, split on them, and stick each apostrophe to whichever neighbouring string is longer. (This is an approximation of the previous step for contractions in other languages, e.g.\ the French \ex{l'} or the Catalan \ex{'ns}.)
    \item Add a prefix character \sow{} to the resulting strings.
    \item Group digits in runs of three in the resulting strings, starting from the right.
    \item Isolate (runs of) hyphens that have a character to the left and the right in the resulting strings.
    \item Lowercase the resulting strings, but do it losslessly by adding a capitalising token as the first pretoken of the string, if the first non-prefix character is a capital.\footnote{E.g.: the string \sow{}{\fontencoding{T2A}\selectfont Шрёдингер} would become the strings \listindex{$\Uparrow$, \sow{}{\fontencoding{T2A}\selectfont шрёдингер}}.}
\end{enumerate}

\subsection{Dataset sizes}
As mentioned, we take the first 30 million examples in the English Fineweb corpus and count how many characters it contains, which is then multiplied by each language's FLORES-200 character premium to obtain a target amount of characters. This target amount is used to truncate the other Fineweb corpora, which are then processed as per above. \autoref{tab:characters} displays this target amount, as well as the amount of characters that remain after $\mathcal F_1$. These are what the vocabulariser sees.

The MorphyNet sizes are in \autoref{tab:morphynet}.

\begin{table}[h]
    \centering
    \resizebox{\linewidth}{!}{
        \begin{tabular}{r|rrr}
    & \bfseries CP & \bfseries Chars taken & \bfseries Chars after $\mathcal F_1$ \\ \hline
    Catalan & 1.104 & $\num{ 98383288869 }$ & $\num{ 34874706586 }$ \\
    Czech & 0.969 & $\num{ 86339772476 }$ & $\num{ 72579997825 }$ \\
    English & 1.000 & $\num{ 89143444024 }$ & $\num{ 73567572983 }$ \\
    Finnish & 1.066 & $\num{ 95002798645 }$ & $\num{ 81977270350 }$ \\
    French & 1.192 & $\num{ 106221644586 }$ & $\num{ 88572587933 }$ \\
    German & 1.168 & $\num{ 104120970800 }$ & $\num{ 87921045430 }$ \\
    Hungarian & 1.052 & $\num{ 93818656458 }$ & $\num{ 80053960264 }$ \\
    Italian & 1.179 & $\num{ 105112724547 }$ & $\num{ 88392589424 }$ \\
    Polish & 1.061 & $\num{ 94618021763 }$ & $\num{ 80750561058 }$ \\
    Portuguese & 1.087 & $\num{ 96862206926 }$ & $\num{ 80670417842 }$ \\
    Russian & 1.090 & $\num{ 97129470868 }$ & $\num{ 83080371759 }$ \\
    S/C/B & 0.993 & $\num{ 88493483075 }$ & $\num{ 74127746557 }$ \\
    Spanish & 1.191 & $\num{ 106137409647 }$ & $\num{ 88220679849 }$ \\
    Swedish & 1.006 & $\num{ 89662026199 }$ & $\num{ 74716740653 }$ \\
\end{tabular}
    }
        \caption{Character amounts for training the tokenisers on Fineweb. "CP" is character premium.}
    \label{tab:characters}
\end{table}

\begin{table}[h]
    \centering
    \resizebox{\linewidth}{!}{
        \begin{tabular}{r|rcrcr}
    &  \bfseries Total & \bfseries =&  \bfseries Infl. & \bfseries +&  \bfseries Deriv.\\ \hline
    Catalan & $\num{133384}$ & = & $\num{125366}$ & + & $\num{8018}$ \\
    Czech & $\num{351298}$ & = & $\num{318962}$ & + & $\num{32336}$ \\
    English & $\num{416202}$ & = & $\num{191071}$ & + & $\num{225131}$ \\
    Finnish & $\num{1677664}$ & = & $\num{1640821}$ & + & $\num{36843}$ \\
    French & $\num{423724}$ & = & $\num{350772}$ & + & $\num{72952}$ \\
    German & $\num{211287}$ & = & $\num{181906}$ & + & $\num{29381}$ \\
    Hungarian & $\num{952408}$ & = & $\num{924232}$ & + & $\num{28176}$ \\
    Italian & $\num{629276}$ & = & $\num{570428}$ & + & $\num{58848}$ \\
    Polish & $\num{58711}$ & = & $\num{0}$ & + & $\num{58711}$ \\
    Portuguese & $\num{288266}$ & = & $\num{276492}$ & + & $\num{11774}$ \\
    Russian & $\num{838539}$ & = & $\num{745500}$ & + & $\num{93039}$ \\
    S/C/B & $\num{2876}$ & = & $\num{0}$ & + & $\num{2876}$ \\
    Spanish & $\num{939284}$ & = & $\num{908507}$ & + & $\num{30777}$ \\
    Swedish & $\num{103899}$ & = & $\num{94655}$ & + & $\num{9244}$ \\
\end{tabular}

    }
    \caption{Amount of examples available in MorphyNet. We take a 250 000-example sample without replacement, in those cases said limit is exceeded.}
    \label{tab:morphynet}
\end{table}

\subsection{Hardware}
The corpora were preprocessed on 14 parallel cores of an Intel Xeon Platinum 8360Y CPU (2.4 GHz) with $\sim$28 GiB of RAM each, totalling the equivalent of a little over 6 CPU days. The parallel runs all finished within 16 hours.

Training the baseline, vanilla BPE tokenisers was done on the same CPU setup but with an expanded $\sim$100 GiB of RAM each, totalling 6 CPU hours (the longest run finishing after 1.5 hours). 

"Fine-tuning" (i.e.\ applying the ReBPE algorithm) over the 250k MorphyNet sample was done on 14 parallel cores of an Intel Core Ultra 7 155H laptop CPU with $\sim$32 GiB of RAM shared across the cores, finishing after 2.5 hours (so, somewhere less than 35 CPU hours total). 

Evaluation on the same setup took 20 minutes (so less than 5 CPU hours). 

We also found that these resources were sufficient for training the baseline tokenisers in most languages of a few million unique words, provided the memory was fully allocated to one language at a time.

    \cleardoublepage
    \section{Algorithms}
Below are pseudocode implementations for the algorithms of \autoref{sec:solution}. They are explained further there. One notable detail is what happens when a binary merge $(p_1,p_2)$ is reified whose result $p_1p_2$ is not part of the vocabulary (when the check on \autoref{line:Vcheck} is successful): in that case, a new merge will be created which occurs \emph{before} any of the tuple merges to which it is subsequently applied but \emph{after} all merges that happen before those. This is done using a fractional rank that is a small offset $\varepsilon$ smaller than the lowest rank of the affected tuple merges.

In these implementations, function calls with * have the structure of the tokeniser $(V,\M_i,\M_o)$ as an implicit input and an implicit output. (Indeed, procedural pseudocode is notationally quite heavy without introducing what are essentially object-oriented fields and methods.)

Variables ending in a question mark are boolean and are used to configure ablations.

\begin{algorithm}[H]
    \caption{ReBPE: iterative BPE-knockout with reification in between.}
    \label{algo:iteration}
    \begin{algorithmic}[1]
        \Function{reBPE}{$V$, $\M_i$, $\M_o$, $\mathcal I$}
            \If{\textsl{anneal?}}
                \State \Call{annealPhase*}{$\D$}
            \EndIf

            \State finished $\gets \mathcal I = 0$
            \State blacklist $\gets \{\}$  
            \For{$i \in 1, ...,\mathcal I$}
                \color{red!40!black}
                \State removed $\gets$ \Call{knockoutPhase*}{$\D$}
                \State finished $\gets$ true
                \State blacklist $\gets$ blacklist$\union$removed

                \If{not \textsl{reify?}}
                    \State \textbf{continue}
                \EndIf 
        
                \color{green!35!black}
                \State added $\gets \Call{reifyPhase*}{\text{blacklist}}$
                \State finished $\gets |\text{added}| = 0$
        
                \If{$|\text{removed} \union \text{added}| = 0$}
                    \State\textbf{break}
                \EndIf 
            \EndForToo
    
            \color{black}
            \If{not finished}
                \State \Call{knockoutPhase*}{$\D$}
            \EndIf
    
    
            \State\Return $(V, \M_i, \M_o)$
        \EndFunction
    \end{algorithmic}
\end{algorithm}

\vfill
\newpage

\begin{algorithm}[H]
    \caption{Reification of a BTE tokeniser}
    \label{algo:reify}
    \resizebox{!}{0.465\textheight}{
    \begin{minipage}{\linewidth}
    \begin{algorithmic}[1]
        \Function{reifyPhase}{$V$, $\M_i$, $\M_o$, $\bcancel\M$}
        \color{blue!50!black}
        \For{$s, m \in \Call{entries}{\M_i}$}
            \If{not \textsl{fix?}}
                \State \textbf{break}
            \EndIf

            \If{$|\Call{parents}{m}| < 3$}
                \State \textbf{continue}                
            \EndIf

            \State \rlap{tokens $\gets \Call{limitedBPE*}{s,\textsc{rank}(m)}$}
            \If{tokens $\neq \Call{parents}{m}$}

                \For{$p \in \Call{parents}{m}$}
                    \State $\M_o(p) \gets \M_o(p) \setminus \{m\}$
                \EndFor
                
                \State $m \gets (\Call{rank}{m}, \text{tokens})$
                \For{$p \in \Call{parents}{m}$}
                    \State $\M_o(p) \gets \M_o(p) \union \{m\}$
                \EndFor
                \State $\M_i(s) \gets m$
                
                \State applied $\gets$ applied $\union \{m\}$
            \EndIf
        \EndForToo

        \color{red!50!black}
        \If{not \textsl{link?} \textbf{and} not \textsl{expand?}}
            \State\Return $(V, \M_i, \M_o)$, applied
        \EndIf

        \State
        new $\gets$ \Call{map}{\texttt{\{\}}}
            \For{$\cdot, m \in \Call{entries}{\M_i}$}
                \State $p_1 \hdots p_n \gets \Call{parents}{m}$
                \If{$n = 2$}
                    \State \textbf{continue}
                \EndIf     

                \For{$i\in 1\hdots n-1$}
                    \State $m_\text{new} \gets (p_i,p_{i+1})$
                    \If{$m_\text{new} \not\in \bcancel\M$}
                        \State\rlap{ new$(m_\text{new}) \gets$ new$(m_\text{new})\! \union\! \{m\}$}
                    \EndIf
                \EndForToo
            \EndForToo


            \color{green!50!black}
            \State applied $\gets \{\}$
            \For{$(p_1,p_2)$, tuples $\in$ \Call{entries}{new}}
                
                \State \rlap{tuples $\gets \{t \in \text{tuples} \mid \Call{find}{(p_1,p_2),t}\}$}
                \If{$|\text{tuples}| = 0$}
                    \State \textbf{continue}
                \EndIf 

    
                \If{$p_1p_2 \not\in V$} \label{line:Vcheck}
                    \If{not \textsl{expand?}}
                        \State \textbf{continue}
                    \EndIf

                    \State $k \gets \Call{rank}{\min(\text{tuples})} - \varepsilon$
                    \State $m \gets (k,(p_1,p_2))$
                    \State $V \gets V\union \{p_1p_2\}$
                    \State $\M_i(p_1p_2) \gets m$
                    \For{$i \in 1\hdots 2$}
                        \State $\M_o(p_i) \gets \M_o(p_i) \union \{m\}$
                    \EndFor
                \Else
                    \State $m \gets \M_i(p_1p_2)$
                \EndIf


                \For{$t \in$ tuples}
                    \If{$\Call{rank}{m} \geq \Call{rank}{t}$}
                        \State \textbf{continue}
                    \EndIf

                    \For{$p \in \Call{parents}{t}$}
                        \State $\M_o(p) \gets \M_o(p) \setminus \{t\}$
                    \EndFor
                    
                    \State $t \gets \Call{replace}{(p_1,p_2),p_1p_2,t}$

                    \For{$p \in \Call{parents}{t}$}
                        \State $\M_o(p) \gets \M_o(p) \union \{t\}$
                    \EndFor
                    \State $\M_i(\Call{child}{t}) \gets t$
                    \State applied $\gets$ applied $\union\{m\}$

                \EndFor
            \EndForToo
            \color{black}
            \State\Return $(V, \M_i, \M_o),$ applied
        \EndFunction
    \end{algorithmic}
    \end{minipage}
    }
\end{algorithm}

    \cleardoublepage
    \onecolumn
\section{Ablations and Iteration Diagnostics}\label{apx:diagnostics}
\begin{minipage}{\linewidth}
\begin{center}
\resizebox{\linewidth}{!}{
	\begin{tabular}{l|cc||ccccccccccccccccc}
	&                               &                              & \multicolumn{2}{c|}{Iteration 0}                                                   & \multicolumn{2}{c|}{Iteration 1}                                                   & \multicolumn{2}{c|}{Iteration 2}                                                  & \multicolumn{2}{c|}{Iteration 3}                                                  & \multicolumn{2}{c|}{Iteration 4}                                                  & \multicolumn{2}{c|}{Iteration 5}                                                  & \multicolumn{2}{c|}{Iteration 6}                                                  & \multicolumn{2}{c|}{Iteration 7}                                                  &                                    \\
	& \rotatebox{90}{\rlap{anneal}} & \rotatebox{90}{\rlap{reify}} & BPE                              & \multicolumn{1}{c|}{+anneal}                    & +knock                           & \multicolumn{1}{c|}{+reify}                     & +knock                           & \multicolumn{1}{c|}{+reify}                    & +knock                           & \multicolumn{1}{c|}{+reify}                    & +knock                           & \multicolumn{1}{c|}{+reify}                    & +knock                           & \multicolumn{1}{c|}{+reify}                    & +knock                           & \multicolumn{1}{c|}{+reify}                    & +knock                           & \multicolumn{1}{c|}{+reify}                    & $F_1$                              \\\hhline{*{20}{=}}
	\multirow{4}{*}{Catalan}    & $\times$                      & $\times$                     & \multirow{4}{*}{23.07}           & \multicolumn{1}{c|}{\cellcolor{black!10}}       & \tgrad[-15][0][15]{+29.33}       & \multicolumn{1}{c|}{\cellcolor{black!10}}       & \tgrad[-15][0][15]{+2.31}        & \multicolumn{1}{c|}{\cellcolor{black!10}}      & \tgrad[-15][0][15]{+0.12}        & \multicolumn{1}{c|}{\cellcolor{black!10}}      & \tgrad[-15][0][15]{+0.00}        & \multicolumn{1}{c|}{\cellcolor{black!10}}      & \cellcolor{black!10}             & \multicolumn{1}{c|}{\cellcolor{black!10}}      & \cellcolor{black!10}             & \multicolumn{1}{c|}{\cellcolor{black!10}}      & \cellcolor{black!10}             & \multicolumn{1}{c|}{\cellcolor{black!10}}      & \tgrad[0][50][100]{54.84}          \\
	& $\times$                      & $\checkmark$                 &                                  & \multicolumn{1}{c|}{\cellcolor{black!10}}       & \tgrad[-15][0][15]{+29.33}       & \multicolumn{1}{c|}{\tgrad[-15][0][15]{-5.02}}  & \tgrad[-15][0][15]{+8.55}        & \multicolumn{1}{c|}{\tgrad[-15][0][15]{-0.65}} & \tgrad[-15][0][15]{+2.50}        & \multicolumn{1}{c|}{\tgrad[-15][0][15]{+0.04}} & \tgrad[-15][0][15]{+0.25}        & \multicolumn{1}{c|}{\tgrad[-15][0][15]{+0.01}} & \tgrad[-15][0][15]{+0.05}        & \multicolumn{1}{c|}{\tgrad[-15][0][15]{+0.00}} & \cellcolor{black!10}             & \multicolumn{1}{c|}{\cellcolor{black!10}}      & \cellcolor{black!10}             & \multicolumn{1}{c|}{\cellcolor{black!10}}      & \tgrad[0][50][100]{58.13}          \\
	& $\checkmark$                  & $\times$                     &                                  & \multicolumn{1}{c|}{\tgrad[-15][0][15]{+4.67}}  & \tgrad[-15][0][15]{+31.02}       & \multicolumn{1}{c|}{\cellcolor{black!10}}       & \tgrad[-15][0][15]{+3.62}        & \multicolumn{1}{c|}{\cellcolor{black!10}}      & \tgrad[-15][0][15]{+0.52}        & \multicolumn{1}{c|}{\cellcolor{black!10}}      & \tgrad[-15][0][15]{+0.01}        & \multicolumn{1}{c|}{\cellcolor{black!10}}      & \cellcolor{black!10}             & \multicolumn{1}{c|}{\cellcolor{black!10}}      & \cellcolor{black!10}             & \multicolumn{1}{c|}{\cellcolor{black!10}}      & \cellcolor{black!10}             & \multicolumn{1}{c|}{\cellcolor{black!10}}      & \tgrad[0][50][100]{62.91}          \\
	& $\checkmark$                  & $\checkmark$                 &                                  & \multicolumn{1}{c|}{\tgrad[-15][0][15]{+4.67}}  & \tgrad[-15][0][15]{+31.02}       & \multicolumn{1}{c|}{\tgrad[-15][0][15]{-9.56}}  & \tgrad[-15][0][15]{+14.33}       & \multicolumn{1}{c|}{\tgrad[-15][0][15]{-1.87}} & \tgrad[-15][0][15]{+4.08}        & \multicolumn{1}{c|}{\tgrad[-15][0][15]{-0.10}} & \tgrad[-15][0][15]{+0.30}        & \multicolumn{1}{c|}{\tgrad[-15][0][15]{+0.00}} & \tgrad[-15][0][15]{+0.01}        & \multicolumn{1}{c|}{\tgrad[-15][0][15]{+0.00}} & \cellcolor{black!10}             & \multicolumn{1}{c|}{\cellcolor{black!10}}      & \cellcolor{black!10}             & \multicolumn{1}{c|}{\cellcolor{black!10}}      & \bfseries \tgrad[0][50][100]{65.95}\\\hhline{*{20}{-}}
	\multirow{4}{*}{Czech}      & $\times$                      & $\times$                     & \multirow{4}{*}{10.33}           & \multicolumn{1}{c|}{\cellcolor{black!10}}       & \tgrad[-15][0][15]{+22.28}       & \multicolumn{1}{c|}{\cellcolor{black!10}}       & \tgrad[-15][0][15]{+2.96}        & \multicolumn{1}{c|}{\cellcolor{black!10}}      & \tgrad[-15][0][15]{+0.21}        & \multicolumn{1}{c|}{\cellcolor{black!10}}      & \cellcolor{black!10}             & \multicolumn{1}{c|}{\cellcolor{black!10}}      & \cellcolor{black!10}             & \multicolumn{1}{c|}{\cellcolor{black!10}}      & \cellcolor{black!10}             & \multicolumn{1}{c|}{\cellcolor{black!10}}      & \cellcolor{black!10}             & \multicolumn{1}{c|}{\cellcolor{black!10}}      & \tgrad[0][50][100]{36.81}          \\
	& $\times$                      & $\checkmark$                 &                                  & \multicolumn{1}{c|}{\cellcolor{black!10}}       & \tgrad[-15][0][15]{+22.28}       & \multicolumn{1}{c|}{\tgrad[-15][0][15]{-5.41}}  & \tgrad[-15][0][15]{+9.53}        & \multicolumn{1}{c|}{\tgrad[-15][0][15]{-1.30}} & \tgrad[-15][0][15]{+1.46}        & \multicolumn{1}{c|}{\tgrad[-15][0][15]{-0.00}} & \tgrad[-15][0][15]{+0.36}        & \multicolumn{1}{c|}{\tgrad[-15][0][15]{-0.04}} & \tgrad[-15][0][15]{+0.04}        & \multicolumn{1}{c|}{\tgrad[-15][0][15]{-0.01}} & \tgrad[-15][0][15]{+0.01}        & \multicolumn{1}{c|}{\tgrad[-15][0][15]{+0.00}} & \cellcolor{black!10}             & \multicolumn{1}{c|}{\cellcolor{black!10}}      & \tgrad[0][50][100]{38.34}          \\
	& $\checkmark$                  & $\times$                     &                                  & \multicolumn{1}{c|}{\tgrad[-15][0][15]{+2.13}}  & \tgrad[-15][0][15]{+24.05}       & \multicolumn{1}{c|}{\cellcolor{black!10}}       & \tgrad[-15][0][15]{+4.41}        & \multicolumn{1}{c|}{\cellcolor{black!10}}      & \tgrad[-15][0][15]{+0.35}        & \multicolumn{1}{c|}{\cellcolor{black!10}}      & \tgrad[-15][0][15]{+0.02}        & \multicolumn{1}{c|}{\cellcolor{black!10}}      & \cellcolor{black!10}             & \multicolumn{1}{c|}{\cellcolor{black!10}}      & \cellcolor{black!10}             & \multicolumn{1}{c|}{\cellcolor{black!10}}      & \cellcolor{black!10}             & \multicolumn{1}{c|}{\cellcolor{black!10}}      & \tgrad[0][50][100]{42.70}          \\
	& $\checkmark$                  & $\checkmark$                 &                                  & \multicolumn{1}{c|}{\tgrad[-15][0][15]{+2.13}}  & \tgrad[-15][0][15]{+24.05}       & \multicolumn{1}{c|}{\tgrad[-15][0][15]{-8.71}}  & \tgrad[-15][0][15]{+14.30}       & \multicolumn{1}{c|}{\tgrad[-15][0][15]{-2.42}} & \tgrad[-15][0][15]{+2.97}        & \multicolumn{1}{c|}{\tgrad[-15][0][15]{-0.04}} & \tgrad[-15][0][15]{+0.55}        & \multicolumn{1}{c|}{\tgrad[-15][0][15]{-0.14}} & \tgrad[-15][0][15]{+0.14}        & \multicolumn{1}{c|}{\tgrad[-15][0][15]{-0.00}} & \tgrad[-15][0][15]{+0.02}        & \multicolumn{1}{c|}{\tgrad[-15][0][15]{-0.00}} & \cellcolor{black!10}             & \multicolumn{1}{c|}{\cellcolor{black!10}}      & \bfseries \tgrad[0][50][100]{44.70}\\\hhline{*{20}{-}}
	\multirow{4}{*}{English}    & $\times$                      & $\times$                     & \multirow{4}{*}{19.11}           & \multicolumn{1}{c|}{\cellcolor{black!10}}       & \tgrad[-15][0][15]{+21.07}       & \multicolumn{1}{c|}{\cellcolor{black!10}}       & \tgrad[-15][0][15]{+0.39}        & \multicolumn{1}{c|}{\cellcolor{black!10}}      & \cellcolor{black!10}             & \multicolumn{1}{c|}{\cellcolor{black!10}}      & \cellcolor{black!10}             & \multicolumn{1}{c|}{\cellcolor{black!10}}      & \cellcolor{black!10}             & \multicolumn{1}{c|}{\cellcolor{black!10}}      & \cellcolor{black!10}             & \multicolumn{1}{c|}{\cellcolor{black!10}}      & \cellcolor{black!10}             & \multicolumn{1}{c|}{\cellcolor{black!10}}      & \tgrad[0][50][100]{40.89}          \\
	& $\times$                      & $\checkmark$                 &                                  & \multicolumn{1}{c|}{\cellcolor{black!10}}       & \tgrad[-15][0][15]{+21.07}       & \multicolumn{1}{c|}{\tgrad[-15][0][15]{-7.15}}  & \tgrad[-15][0][15]{+7.56}        & \multicolumn{1}{c|}{\tgrad[-15][0][15]{-0.63}} & \tgrad[-15][0][15]{+1.22}        & \multicolumn{1}{c|}{\tgrad[-15][0][15]{-0.10}} & \tgrad[-15][0][15]{+0.11}        & \multicolumn{1}{c|}{\tgrad[-15][0][15]{-0.00}} & \tgrad[-15][0][15]{+0.01}        & \multicolumn{1}{c|}{\tgrad[-15][0][15]{+0.00}} & \cellcolor{black!10}             & \multicolumn{1}{c|}{\cellcolor{black!10}}      & \cellcolor{black!10}             & \multicolumn{1}{c|}{\cellcolor{black!10}}      & \tgrad[0][50][100]{41.52}          \\
	& $\checkmark$                  & $\times$                     &                                  & \multicolumn{1}{c|}{\tgrad[-15][0][15]{+3.91}}  & \tgrad[-15][0][15]{+21.95}       & \multicolumn{1}{c|}{\cellcolor{black!10}}       & \tgrad[-15][0][15]{+1.48}        & \multicolumn{1}{c|}{\cellcolor{black!10}}      & \cellcolor{black!10}             & \multicolumn{1}{c|}{\cellcolor{black!10}}      & \cellcolor{black!10}             & \multicolumn{1}{c|}{\cellcolor{black!10}}      & \cellcolor{black!10}             & \multicolumn{1}{c|}{\cellcolor{black!10}}      & \cellcolor{black!10}             & \multicolumn{1}{c|}{\cellcolor{black!10}}      & \cellcolor{black!10}             & \multicolumn{1}{c|}{\cellcolor{black!10}}      & \tgrad[0][50][100]{46.86}          \\
	& $\checkmark$                  & $\checkmark$                 &                                  & \multicolumn{1}{c|}{\tgrad[-15][0][15]{+3.91}}  & \tgrad[-15][0][15]{+21.95}       & \multicolumn{1}{c|}{\tgrad[-15][0][15]{-10.58}} & \tgrad[-15][0][15]{+11.05}       & \multicolumn{1}{c|}{\tgrad[-15][0][15]{-1.67}} & \tgrad[-15][0][15]{+3.49}        & \multicolumn{1}{c|}{\tgrad[-15][0][15]{-0.18}} & \tgrad[-15][0][15]{+0.32}        & \multicolumn{1}{c|}{\tgrad[-15][0][15]{+0.00}} & \tgrad[-15][0][15]{+0.02}        & \multicolumn{1}{c|}{\tgrad[-15][0][15]{-0.00}} & \cellcolor{black!10}             & \multicolumn{1}{c|}{\cellcolor{black!10}}      & \cellcolor{black!10}             & \multicolumn{1}{c|}{\cellcolor{black!10}}      & \bfseries \tgrad[0][50][100]{47.86}\\\hhline{*{20}{-}}
	\multirow{4}{*}{Finnish}    & $\times$                      & $\times$                     & \multirow{4}{*}{14.64}           & \multicolumn{1}{c|}{\cellcolor{black!10}}       & \tgrad[-15][0][15]{+13.76}       & \multicolumn{1}{c|}{\cellcolor{black!10}}       & \tgrad[-15][0][15]{+0.98}        & \multicolumn{1}{c|}{\cellcolor{black!10}}      & \tgrad[-15][0][15]{+0.00}        & \multicolumn{1}{c|}{\cellcolor{black!10}}      & \cellcolor{black!10}             & \multicolumn{1}{c|}{\cellcolor{black!10}}      & \cellcolor{black!10}             & \multicolumn{1}{c|}{\cellcolor{black!10}}      & \cellcolor{black!10}             & \multicolumn{1}{c|}{\cellcolor{black!10}}      & \cellcolor{black!10}             & \multicolumn{1}{c|}{\cellcolor{black!10}}      & \tgrad[0][50][100]{29.44}          \\
	& $\times$                      & $\checkmark$                 &                                  & \multicolumn{1}{c|}{\cellcolor{black!10}}       & \tgrad[-15][0][15]{+13.76}       & \multicolumn{1}{c|}{\tgrad[-15][0][15]{-0.80}}  & \tgrad[-15][0][15]{+2.25}        & \multicolumn{1}{c|}{\tgrad[-15][0][15]{-0.08}} & \tgrad[-15][0][15]{+0.20}        & \multicolumn{1}{c|}{\tgrad[-15][0][15]{+0.00}} & \tgrad[-15][0][15]{+0.01}        & \multicolumn{1}{c|}{\tgrad[-15][0][15]{+0.00}} & \cellcolor{black!10}             & \multicolumn{1}{c|}{\cellcolor{black!10}}      & \cellcolor{black!10}             & \multicolumn{1}{c|}{\cellcolor{black!10}}      & \cellcolor{black!10}             & \multicolumn{1}{c|}{\cellcolor{black!10}}      & \tgrad[0][50][100]{30.02}          \\
	& $\checkmark$                  & $\times$                     &                                  & \multicolumn{1}{c|}{\tgrad[-15][0][15]{+3.15}}  & \tgrad[-15][0][15]{+15.50}       & \multicolumn{1}{c|}{\cellcolor{black!10}}       & \tgrad[-15][0][15]{+1.85}        & \multicolumn{1}{c|}{\cellcolor{black!10}}      & \tgrad[-15][0][15]{+0.02}        & \multicolumn{1}{c|}{\cellcolor{black!10}}      & \cellcolor{black!10}             & \multicolumn{1}{c|}{\cellcolor{black!10}}      & \cellcolor{black!10}             & \multicolumn{1}{c|}{\cellcolor{black!10}}      & \cellcolor{black!10}             & \multicolumn{1}{c|}{\cellcolor{black!10}}      & \cellcolor{black!10}             & \multicolumn{1}{c|}{\cellcolor{black!10}}      & \tgrad[0][50][100]{35.22}          \\
	& $\checkmark$                  & $\checkmark$                 &                                  & \multicolumn{1}{c|}{\tgrad[-15][0][15]{+3.15}}  & \tgrad[-15][0][15]{+15.50}       & \multicolumn{1}{c|}{\tgrad[-15][0][15]{-3.22}}  & \tgrad[-15][0][15]{+5.37}        & \multicolumn{1}{c|}{\tgrad[-15][0][15]{-0.50}} & \tgrad[-15][0][15]{+0.73}        & \multicolumn{1}{c|}{\tgrad[-15][0][15]{-0.01}} & \tgrad[-15][0][15]{+0.05}        & \multicolumn{1}{c|}{\tgrad[-15][0][15]{+0.00}} & \tgrad[-15][0][15]{+0.00}        & \multicolumn{1}{c|}{\tgrad[-15][0][15]{+0.00}} & \cellcolor{black!10}             & \multicolumn{1}{c|}{\cellcolor{black!10}}      & \cellcolor{black!10}             & \multicolumn{1}{c|}{\cellcolor{black!10}}      & \bfseries \tgrad[0][50][100]{35.78}\\\hhline{*{20}{-}}
	\multirow{4}{*}{French}     & $\times$                      & $\times$                     & \multirow{4}{*}{24.82}           & \multicolumn{1}{c|}{\cellcolor{black!10}}       & \tgrad[-15][0][15]{+15.36}       & \multicolumn{1}{c|}{\cellcolor{black!10}}       & \tgrad[-15][0][15]{+0.56}        & \multicolumn{1}{c|}{\cellcolor{black!10}}      & \tgrad[-15][0][15]{+0.00}        & \multicolumn{1}{c|}{\cellcolor{black!10}}      & \cellcolor{black!10}             & \multicolumn{1}{c|}{\cellcolor{black!10}}      & \cellcolor{black!10}             & \multicolumn{1}{c|}{\cellcolor{black!10}}      & \cellcolor{black!10}             & \multicolumn{1}{c|}{\cellcolor{black!10}}      & \cellcolor{black!10}             & \multicolumn{1}{c|}{\cellcolor{black!10}}      & \tgrad[0][50][100]{40.99}          \\
	& $\times$                      & $\checkmark$                 &                                  & \multicolumn{1}{c|}{\cellcolor{black!10}}       & \tgrad[-15][0][15]{+15.36}       & \multicolumn{1}{c|}{\tgrad[-15][0][15]{-1.57}}  & \tgrad[-15][0][15]{+3.26}        & \multicolumn{1}{c|}{\tgrad[-15][0][15]{-0.16}} & \tgrad[-15][0][15]{+0.33}        & \multicolumn{1}{c|}{\tgrad[-15][0][15]{+0.27}} & \tgrad[-15][0][15]{+0.01}        & \multicolumn{1}{c|}{\tgrad[-15][0][15]{+0.00}} & \cellcolor{black!10}             & \multicolumn{1}{c|}{\cellcolor{black!10}}      & \cellcolor{black!10}             & \multicolumn{1}{c|}{\cellcolor{black!10}}      & \cellcolor{black!10}             & \multicolumn{1}{c|}{\cellcolor{black!10}}      & \tgrad[0][50][100]{42.59}          \\
	& $\checkmark$                  & $\times$                     &                                  & \multicolumn{1}{c|}{\tgrad[-15][0][15]{+6.93}}  & \tgrad[-15][0][15]{+19.31}       & \multicolumn{1}{c|}{\cellcolor{black!10}}       & \tgrad[-15][0][15]{+0.94}        & \multicolumn{1}{c|}{\cellcolor{black!10}}      & \tgrad[-15][0][15]{+0.01}        & \multicolumn{1}{c|}{\cellcolor{black!10}}      & \cellcolor{black!10}             & \multicolumn{1}{c|}{\cellcolor{black!10}}      & \cellcolor{black!10}             & \multicolumn{1}{c|}{\cellcolor{black!10}}      & \cellcolor{black!10}             & \multicolumn{1}{c|}{\cellcolor{black!10}}      & \cellcolor{black!10}             & \multicolumn{1}{c|}{\cellcolor{black!10}}      & \tgrad[0][50][100]{52.42}          \\
	& $\checkmark$                  & $\checkmark$                 &                                  & \multicolumn{1}{c|}{\tgrad[-15][0][15]{+6.93}}  & \tgrad[-15][0][15]{+19.31}       & \multicolumn{1}{c|}{\tgrad[-15][0][15]{-6.57}}  & \tgrad[-15][0][15]{+7.87}        & \multicolumn{1}{c|}{\tgrad[-15][0][15]{-1.12}} & \tgrad[-15][0][15]{+1.40}        & \multicolumn{1}{c|}{\tgrad[-15][0][15]{-0.02}} & \tgrad[-15][0][15]{+0.03}        & \multicolumn{1}{c|}{\tgrad[-15][0][15]{+0.00}} & \cellcolor{black!10}             & \multicolumn{1}{c|}{\cellcolor{black!10}}      & \cellcolor{black!10}             & \multicolumn{1}{c|}{\cellcolor{black!10}}      & \cellcolor{black!10}             & \multicolumn{1}{c|}{\cellcolor{black!10}}      & \bfseries \tgrad[0][50][100]{53.07}\\\hhline{*{20}{-}}
	\multirow{4}{*}{German}     & $\times$                      & $\times$                     & \multirow{4}{*}{13.98}           & \multicolumn{1}{c|}{\cellcolor{black!10}}       & \tgrad[-15][0][15]{+9.08}        & \multicolumn{1}{c|}{\cellcolor{black!10}}       & \tgrad[-15][0][15]{+0.46}        & \multicolumn{1}{c|}{\cellcolor{black!10}}      & \cellcolor{black!10}             & \multicolumn{1}{c|}{\cellcolor{black!10}}      & \cellcolor{black!10}             & \multicolumn{1}{c|}{\cellcolor{black!10}}      & \cellcolor{black!10}             & \multicolumn{1}{c|}{\cellcolor{black!10}}      & \cellcolor{black!10}             & \multicolumn{1}{c|}{\cellcolor{black!10}}      & \cellcolor{black!10}             & \multicolumn{1}{c|}{\cellcolor{black!10}}      & \tgrad[0][50][100]{28.28}          \\
	& $\times$                      & $\checkmark$                 &                                  & \multicolumn{1}{c|}{\cellcolor{black!10}}       & \tgrad[-15][0][15]{+9.08}        & \multicolumn{1}{c|}{\tgrad[-15][0][15]{-1.48}}  & \tgrad[-15][0][15]{+2.09}        & \multicolumn{1}{c|}{\tgrad[-15][0][15]{-0.22}} & \tgrad[-15][0][15]{+0.28}        & \multicolumn{1}{c|}{\tgrad[-15][0][15]{-0.02}} & \tgrad[-15][0][15]{+0.02}        & \multicolumn{1}{c|}{\tgrad[-15][0][15]{+0.00}} & \cellcolor{black!10}             & \multicolumn{1}{c|}{\cellcolor{black!10}}      & \cellcolor{black!10}             & \multicolumn{1}{c|}{\cellcolor{black!10}}      & \cellcolor{black!10}             & \multicolumn{1}{c|}{\cellcolor{black!10}}      & \tgrad[0][50][100]{28.56}          \\
	& $\checkmark$                  & $\times$                     &                                  & \multicolumn{1}{c|}{\tgrad[-15][0][15]{+2.43}}  & \tgrad[-15][0][15]{+9.69}        & \multicolumn{1}{c|}{\cellcolor{black!10}}       & \tgrad[-15][0][15]{+1.25}        & \multicolumn{1}{c|}{\cellcolor{black!10}}      & \cellcolor{black!10}             & \multicolumn{1}{c|}{\cellcolor{black!10}}      & \cellcolor{black!10}             & \multicolumn{1}{c|}{\cellcolor{black!10}}      & \cellcolor{black!10}             & \multicolumn{1}{c|}{\cellcolor{black!10}}      & \cellcolor{black!10}             & \multicolumn{1}{c|}{\cellcolor{black!10}}      & \cellcolor{black!10}             & \multicolumn{1}{c|}{\cellcolor{black!10}}      & \tgrad[0][50][100]{34.13}          \\
	& $\checkmark$                  & $\checkmark$                 &                                  & \multicolumn{1}{c|}{\tgrad[-15][0][15]{+2.43}}  & \tgrad[-15][0][15]{+9.69}        & \multicolumn{1}{c|}{\tgrad[-15][0][15]{-2.91}}  & \tgrad[-15][0][15]{+3.98}        & \multicolumn{1}{c|}{\tgrad[-15][0][15]{-0.34}} & \tgrad[-15][0][15]{+0.54}        & \multicolumn{1}{c|}{\tgrad[-15][0][15]{-0.02}} & \tgrad[-15][0][15]{+0.09}        & \multicolumn{1}{c|}{\tgrad[-15][0][15]{+0.00}} & \cellcolor{black!10}             & \multicolumn{1}{c|}{\cellcolor{black!10}}      & \cellcolor{black!10}             & \multicolumn{1}{c|}{\cellcolor{black!10}}      & \cellcolor{black!10}             & \multicolumn{1}{c|}{\cellcolor{black!10}}      & \bfseries \tgrad[0][50][100]{34.31}\\\hhline{*{20}{-}}
	\multirow{4}{*}{Hungarian}  & $\times$                      & $\times$                     & \multirow{4}{*}{41.60}           & \multicolumn{1}{c|}{\cellcolor{black!10}}       & \tgrad[-15][0][15]{+16.30}       & \multicolumn{1}{c|}{\cellcolor{black!10}}       & \tgrad[-15][0][15]{+0.78}        & \multicolumn{1}{c|}{\cellcolor{black!10}}      & \tgrad[-15][0][15]{+0.01}        & \multicolumn{1}{c|}{\cellcolor{black!10}}      & \cellcolor{black!10}             & \multicolumn{1}{c|}{\cellcolor{black!10}}      & \cellcolor{black!10}             & \multicolumn{1}{c|}{\cellcolor{black!10}}      & \cellcolor{black!10}             & \multicolumn{1}{c|}{\cellcolor{black!10}}      & \cellcolor{black!10}             & \multicolumn{1}{c|}{\cellcolor{black!10}}      & \tgrad[0][50][100]{59.46}          \\
	& $\times$                      & $\checkmark$                 &                                  & \multicolumn{1}{c|}{\cellcolor{black!10}}       & \tgrad[-15][0][15]{+16.30}       & \multicolumn{1}{c|}{\tgrad[-15][0][15]{-1.53}}  & \tgrad[-15][0][15]{+3.07}        & \multicolumn{1}{c|}{\tgrad[-15][0][15]{-0.88}} & \tgrad[-15][0][15]{+1.20}        & \multicolumn{1}{c|}{\tgrad[-15][0][15]{-0.01}} & \tgrad[-15][0][15]{+0.01}        & \multicolumn{1}{c|}{\tgrad[-15][0][15]{+0.00}} & \tgrad[-15][0][15]{+0.00}        & \multicolumn{1}{c|}{\tgrad[-15][0][15]{+0.00}} & \cellcolor{black!10}             & \multicolumn{1}{c|}{\cellcolor{black!10}}      & \cellcolor{black!10}             & \multicolumn{1}{c|}{\cellcolor{black!10}}      & \tgrad[0][50][100]{60.56}          \\
	& $\checkmark$                  & $\times$                     &                                  & \multicolumn{1}{c|}{\tgrad[-15][0][15]{+10.18}} & \tgrad[-15][0][15]{+18.54}       & \multicolumn{1}{c|}{\cellcolor{black!10}}       & \tgrad[-15][0][15]{+1.33}        & \multicolumn{1}{c|}{\cellcolor{black!10}}      & \tgrad[-15][0][15]{+0.04}        & \multicolumn{1}{c|}{\cellcolor{black!10}}      & \cellcolor{black!10}             & \multicolumn{1}{c|}{\cellcolor{black!10}}      & \cellcolor{black!10}             & \multicolumn{1}{c|}{\cellcolor{black!10}}      & \cellcolor{black!10}             & \multicolumn{1}{c|}{\cellcolor{black!10}}      & \cellcolor{black!10}             & \multicolumn{1}{c|}{\cellcolor{black!10}}      & \tgrad[0][50][100]{72.85}          \\
	& $\checkmark$                  & $\checkmark$                 &                                  & \multicolumn{1}{c|}{\tgrad[-15][0][15]{+10.18}} & \tgrad[-15][0][15]{+18.54}       & \multicolumn{1}{c|}{\tgrad[-15][0][15]{-4.13}}  & \tgrad[-15][0][15]{+5.77}        & \multicolumn{1}{c|}{\tgrad[-15][0][15]{-1.04}} & \tgrad[-15][0][15]{+1.63}        & \multicolumn{1}{c|}{\tgrad[-15][0][15]{-0.05}} & \tgrad[-15][0][15]{+0.15}        & \multicolumn{1}{c|}{\tgrad[-15][0][15]{-0.00}} & \tgrad[-15][0][15]{+0.00}        & \multicolumn{1}{c|}{\tgrad[-15][0][15]{+0.00}} & \cellcolor{black!10}             & \multicolumn{1}{c|}{\cellcolor{black!10}}      & \cellcolor{black!10}             & \multicolumn{1}{c|}{\cellcolor{black!10}}      & \bfseries \tgrad[0][50][100]{73.85}\\\hhline{*{20}{-}}
	\multirow{4}{*}{Italian}    & $\times$                      & $\times$                     & \multirow{4}{*}{11.57}           & \multicolumn{1}{c|}{\cellcolor{black!10}}       & \tgrad[-15][0][15]{+14.07}       & \multicolumn{1}{c|}{\cellcolor{black!10}}       & \tgrad[-15][0][15]{+0.40}        & \multicolumn{1}{c|}{\cellcolor{black!10}}      & \cellcolor{black!10}             & \multicolumn{1}{c|}{\cellcolor{black!10}}      & \cellcolor{black!10}             & \multicolumn{1}{c|}{\cellcolor{black!10}}      & \cellcolor{black!10}             & \multicolumn{1}{c|}{\cellcolor{black!10}}      & \cellcolor{black!10}             & \multicolumn{1}{c|}{\cellcolor{black!10}}      & \cellcolor{black!10}             & \multicolumn{1}{c|}{\cellcolor{black!10}}      & \tgrad[0][50][100]{26.05}          \\
	& $\times$                      & $\checkmark$                 &                                  & \multicolumn{1}{c|}{\cellcolor{black!10}}       & \tgrad[-15][0][15]{+14.07}       & \multicolumn{1}{c|}{\tgrad[-15][0][15]{-2.90}}  & \tgrad[-15][0][15]{+3.97}        & \multicolumn{1}{c|}{\tgrad[-15][0][15]{-0.05}} & \tgrad[-15][0][15]{+0.68}        & \multicolumn{1}{c|}{\tgrad[-15][0][15]{+0.01}} & \tgrad[-15][0][15]{+0.18}        & \multicolumn{1}{c|}{\tgrad[-15][0][15]{-0.02}} & \tgrad[-15][0][15]{+0.02}        & \multicolumn{1}{c|}{\tgrad[-15][0][15]{-0.00}} & \tgrad[-15][0][15]{+0.01}        & \multicolumn{1}{c|}{\tgrad[-15][0][15]{-0.00}} & \cellcolor{black!10}             & \multicolumn{1}{c|}{\cellcolor{black!10}}      & \tgrad[0][50][100]{27.54}          \\
	& $\checkmark$                  & $\times$                     &                                  & \multicolumn{1}{c|}{\tgrad[-15][0][15]{+3.34}}  & \tgrad[-15][0][15]{+15.75}       & \multicolumn{1}{c|}{\cellcolor{black!10}}       & \tgrad[-15][0][15]{+1.63}        & \multicolumn{1}{c|}{\cellcolor{black!10}}      & \tgrad[-15][0][15]{+0.01}        & \multicolumn{1}{c|}{\cellcolor{black!10}}      & \cellcolor{black!10}             & \multicolumn{1}{c|}{\cellcolor{black!10}}      & \cellcolor{black!10}             & \multicolumn{1}{c|}{\cellcolor{black!10}}      & \cellcolor{black!10}             & \multicolumn{1}{c|}{\cellcolor{black!10}}      & \cellcolor{black!10}             & \multicolumn{1}{c|}{\cellcolor{black!10}}      & \tgrad[0][50][100]{32.31}          \\
	& $\checkmark$                  & $\checkmark$                 &                                  & \multicolumn{1}{c|}{\tgrad[-15][0][15]{+3.34}}  & \tgrad[-15][0][15]{+15.75}       & \multicolumn{1}{c|}{\tgrad[-15][0][15]{-7.10}}  & \tgrad[-15][0][15]{+9.25}        & \multicolumn{1}{c|}{\tgrad[-15][0][15]{-0.61}} & \tgrad[-15][0][15]{+1.40}        & \multicolumn{1}{c|}{\tgrad[-15][0][15]{+0.00}} & \tgrad[-15][0][15]{+0.22}        & \multicolumn{1}{c|}{\tgrad[-15][0][15]{-0.00}} & \tgrad[-15][0][15]{+0.01}        & \multicolumn{1}{c|}{\tgrad[-15][0][15]{-0.00}} & \tgrad[-15][0][15]{+0.01}        & \multicolumn{1}{c|}{\tgrad[-15][0][15]{-0.00}} & \cellcolor{black!10}             & \multicolumn{1}{c|}{\cellcolor{black!10}}      & \bfseries \tgrad[0][50][100]{33.86}\\\hhline{*{20}{-}}
	\multirow{4}{*}{Polish}     & $\times$                      & $\times$                     & \multirow{4}{*}{18.46}           & \multicolumn{1}{c|}{\cellcolor{black!10}}       & \tgrad[-15][0][15]{+17.93}       & \multicolumn{1}{c|}{\cellcolor{black!10}}       & \tgrad[-15][0][15]{+0.56}        & \multicolumn{1}{c|}{\cellcolor{black!10}}      & \tgrad[-15][0][15]{+0.00}        & \multicolumn{1}{c|}{\cellcolor{black!10}}      & \cellcolor{black!10}             & \multicolumn{1}{c|}{\cellcolor{black!10}}      & \cellcolor{black!10}             & \multicolumn{1}{c|}{\cellcolor{black!10}}      & \cellcolor{black!10}             & \multicolumn{1}{c|}{\cellcolor{black!10}}      & \cellcolor{black!10}             & \multicolumn{1}{c|}{\cellcolor{black!10}}      & \tgrad[0][50][100]{37.70}          \\
	& $\times$                      & $\checkmark$                 &                                  & \multicolumn{1}{c|}{\cellcolor{black!10}}       & \tgrad[-15][0][15]{+17.93}       & \multicolumn{1}{c|}{\tgrad[-15][0][15]{-2.24}}  & \tgrad[-15][0][15]{+4.16}        & \multicolumn{1}{c|}{\tgrad[-15][0][15]{-0.45}} & \tgrad[-15][0][15]{+0.78}        & \multicolumn{1}{c|}{\tgrad[-15][0][15]{+0.01}} & \tgrad[-15][0][15]{+0.02}        & \multicolumn{1}{c|}{\tgrad[-15][0][15]{+0.00}} & \cellcolor{black!10}             & \multicolumn{1}{c|}{\cellcolor{black!10}}      & \cellcolor{black!10}             & \multicolumn{1}{c|}{\cellcolor{black!10}}      & \cellcolor{black!10}             & \multicolumn{1}{c|}{\cellcolor{black!10}}      & \tgrad[0][50][100]{39.45}          \\
	& $\checkmark$                  & $\times$                     &                                  & \multicolumn{1}{c|}{\tgrad[-15][0][15]{+3.09}}  & \tgrad[-15][0][15]{+17.53}       & \multicolumn{1}{c|}{\cellcolor{black!10}}       & \tgrad[-15][0][15]{+2.40}        & \multicolumn{1}{c|}{\cellcolor{black!10}}      & \tgrad[-15][0][15]{+0.01}        & \multicolumn{1}{c|}{\cellcolor{black!10}}      & \cellcolor{black!10}             & \multicolumn{1}{c|}{\cellcolor{black!10}}      & \cellcolor{black!10}             & \multicolumn{1}{c|}{\cellcolor{black!10}}      & \cellcolor{black!10}             & \multicolumn{1}{c|}{\cellcolor{black!10}}      & \cellcolor{black!10}             & \multicolumn{1}{c|}{\cellcolor{black!10}}      & \tgrad[0][50][100]{42.44}          \\
	& $\checkmark$                  & $\checkmark$                 &                                  & \multicolumn{1}{c|}{\tgrad[-15][0][15]{+3.09}}  & \tgrad[-15][0][15]{+17.53}       & \multicolumn{1}{c|}{\tgrad[-15][0][15]{-4.15}}  & \tgrad[-15][0][15]{+8.08}        & \multicolumn{1}{c|}{\tgrad[-15][0][15]{-0.83}} & \tgrad[-15][0][15]{+1.57}        & \multicolumn{1}{c|}{\tgrad[-15][0][15]{-0.01}} & \tgrad[-15][0][15]{+0.09}        & \multicolumn{1}{c|}{\tgrad[-15][0][15]{+0.00}} & \cellcolor{black!10}             & \multicolumn{1}{c|}{\cellcolor{black!10}}      & \cellcolor{black!10}             & \multicolumn{1}{c|}{\cellcolor{black!10}}      & \cellcolor{black!10}             & \multicolumn{1}{c|}{\cellcolor{black!10}}      & \bfseries \tgrad[0][50][100]{44.86}\\\hhline{*{20}{-}}
	\multirow{4}{*}{Portuguese} & $\times$                      & $\times$                     & \multirow{4}{*}{22.78}           & \multicolumn{1}{c|}{\cellcolor{black!10}}       & \tgrad[-15][0][15]{+20.39}       & \multicolumn{1}{c|}{\cellcolor{black!10}}       & \tgrad[-15][0][15]{+0.98}        & \multicolumn{1}{c|}{\cellcolor{black!10}}      & \tgrad[-15][0][15]{+0.01}        & \multicolumn{1}{c|}{\cellcolor{black!10}}      & \cellcolor{black!10}             & \multicolumn{1}{c|}{\cellcolor{black!10}}      & \cellcolor{black!10}             & \multicolumn{1}{c|}{\cellcolor{black!10}}      & \cellcolor{black!10}             & \multicolumn{1}{c|}{\cellcolor{black!10}}      & \cellcolor{black!10}             & \multicolumn{1}{c|}{\cellcolor{black!10}}      & \tgrad[0][50][100]{44.18}          \\
	& $\times$                      & $\checkmark$                 &                                  & \multicolumn{1}{c|}{\cellcolor{black!10}}       & \tgrad[-15][0][15]{+20.39}       & \multicolumn{1}{c|}{\tgrad[-15][0][15]{-0.43}}  & \tgrad[-15][0][15]{+3.82}        & \multicolumn{1}{c|}{\tgrad[-15][0][15]{+0.11}} & \tgrad[-15][0][15]{+0.40}        & \multicolumn{1}{c|}{\tgrad[-15][0][15]{+0.00}} & \tgrad[-15][0][15]{+0.02}        & \multicolumn{1}{c|}{\tgrad[-15][0][15]{+0.00}} & \cellcolor{black!10}             & \multicolumn{1}{c|}{\cellcolor{black!10}}      & \cellcolor{black!10}             & \multicolumn{1}{c|}{\cellcolor{black!10}}      & \cellcolor{black!10}             & \multicolumn{1}{c|}{\cellcolor{black!10}}      & \tgrad[0][50][100]{47.11}          \\
	& $\checkmark$                  & $\times$                     &                                  & \multicolumn{1}{c|}{\tgrad[-15][0][15]{+7.10}}  & \tgrad[-15][0][15]{+26.32}       & \multicolumn{1}{c|}{\cellcolor{black!10}}       & \tgrad[-15][0][15]{+1.94}        & \multicolumn{1}{c|}{\cellcolor{black!10}}      & \tgrad[-15][0][15]{+0.02}        & \multicolumn{1}{c|}{\cellcolor{black!10}}      & \cellcolor{black!10}             & \multicolumn{1}{c|}{\cellcolor{black!10}}      & \cellcolor{black!10}             & \multicolumn{1}{c|}{\cellcolor{black!10}}      & \cellcolor{black!10}             & \multicolumn{1}{c|}{\cellcolor{black!10}}      & \cellcolor{black!10}             & \multicolumn{1}{c|}{\cellcolor{black!10}}      & \tgrad[0][50][100]{58.20}          \\
	& $\checkmark$                  & $\checkmark$                 &                                  & \multicolumn{1}{c|}{\tgrad[-15][0][15]{+7.10}}  & \tgrad[-15][0][15]{+26.32}       & \multicolumn{1}{c|}{\tgrad[-15][0][15]{-9.91}}  & \tgrad[-15][0][15]{+12.48}       & \multicolumn{1}{c|}{\tgrad[-15][0][15]{-0.83}} & \tgrad[-15][0][15]{+1.21}        & \multicolumn{1}{c|}{\tgrad[-15][0][15]{+0.03}} & \tgrad[-15][0][15]{+0.04}        & \multicolumn{1}{c|}{\tgrad[-15][0][15]{+0.00}} & \cellcolor{black!10}             & \multicolumn{1}{c|}{\cellcolor{black!10}}      & \cellcolor{black!10}             & \multicolumn{1}{c|}{\cellcolor{black!10}}      & \cellcolor{black!10}             & \multicolumn{1}{c|}{\cellcolor{black!10}}      & \bfseries \tgrad[0][50][100]{59.26}\\\hhline{*{20}{-}}
	\multirow{4}{*}{Russian}    & $\times$                      & $\times$                     & \multirow{4}{*}{16.73}           & \multicolumn{1}{c|}{\cellcolor{black!10}}       & \tgrad[-15][0][15]{+18.08}       & \multicolumn{1}{c|}{\cellcolor{black!10}}       & \tgrad[-15][0][15]{+4.17}        & \multicolumn{1}{c|}{\cellcolor{black!10}}      & \tgrad[-15][0][15]{+0.05}        & \multicolumn{1}{c|}{\cellcolor{black!10}}      & \tgrad[-15][0][15]{+0.00}        & \multicolumn{1}{c|}{\cellcolor{black!10}}      & \cellcolor{black!10}             & \multicolumn{1}{c|}{\cellcolor{black!10}}      & \cellcolor{black!10}             & \multicolumn{1}{c|}{\cellcolor{black!10}}      & \cellcolor{black!10}             & \multicolumn{1}{c|}{\cellcolor{black!10}}      & \tgrad[0][50][100]{39.04}          \\
	& $\times$                      & $\checkmark$                 &                                  & \multicolumn{1}{c|}{\cellcolor{black!10}}       & \tgrad[-15][0][15]{+18.08}       & \multicolumn{1}{c|}{\tgrad[-15][0][15]{-3.44}}  & \tgrad[-15][0][15]{+13.00}       & \multicolumn{1}{c|}{\tgrad[-15][0][15]{-6.37}} & \tgrad[-15][0][15]{+9.00}        & \multicolumn{1}{c|}{\tgrad[-15][0][15]{-1.86}} & \tgrad[-15][0][15]{+1.99}        & \multicolumn{1}{c|}{\tgrad[-15][0][15]{-0.76}} & \tgrad[-15][0][15]{+0.97}        & \multicolumn{1}{c|}{\tgrad[-15][0][15]{+0.00}} & \tgrad[-15][0][15]{+0.68}        & \multicolumn{1}{c|}{\tgrad[-15][0][15]{-1.12}} & \tgrad[-15][0][15]{+1.16}        & \multicolumn{1}{c|}{\tgrad[-15][0][15]{+0.00}} & \tgrad[0][50][100]{48.08}          \\
	& $\checkmark$                  & $\times$                     &                                  & \multicolumn{1}{c|}{\tgrad[-15][0][15]{+3.44}}  & \tgrad[-15][0][15]{+19.33}       & \multicolumn{1}{c|}{\cellcolor{black!10}}       & \tgrad[-15][0][15]{+5.19}        & \multicolumn{1}{c|}{\cellcolor{black!10}}      & \tgrad[-15][0][15]{+0.25}        & \multicolumn{1}{c|}{\cellcolor{black!10}}      & \tgrad[-15][0][15]{+0.52}        & \multicolumn{1}{c|}{\cellcolor{black!10}}      & \cellcolor{black!10}             & \multicolumn{1}{c|}{\cellcolor{black!10}}      & \cellcolor{black!10}             & \multicolumn{1}{c|}{\cellcolor{black!10}}      & \cellcolor{black!10}             & \multicolumn{1}{c|}{\cellcolor{black!10}}      & \tgrad[0][50][100]{45.48}          \\
	& $\checkmark$                  & $\checkmark$                 &                                  & \multicolumn{1}{c|}{\tgrad[-15][0][15]{+3.44}}  & \tgrad[-15][0][15]{+19.33}       & \multicolumn{1}{c|}{\tgrad[-15][0][15]{-8.23}}  & \tgrad[-15][0][15]{+16.03}       & \multicolumn{1}{c|}{\tgrad[-15][0][15]{-7.47}} & \tgrad[-15][0][15]{+10.96}       & \multicolumn{1}{c|}{\tgrad[-15][0][15]{-2.21}} & \tgrad[-15][0][15]{+3.61}        & \multicolumn{1}{c|}{\tgrad[-15][0][15]{-1.11}} & \tgrad[-15][0][15]{+1.31}        & \multicolumn{1}{c|}{\tgrad[-15][0][15]{-0.01}} & \tgrad[-15][0][15]{+0.92}        & \multicolumn{1}{c|}{\tgrad[-15][0][15]{-1.29}} & \tgrad[-15][0][15]{+1.29}        & \multicolumn{1}{c|}{\tgrad[-15][0][15]{+0.00}} & \bfseries \tgrad[0][50][100]{53.34}\\\hhline{*{20}{-}}
	\multirow{4}{*}{S/C/B}      & $\times$                      & $\times$                     & \multirow{4}{*}{19.75}           & \multicolumn{1}{c|}{\cellcolor{black!10}}       & \tgrad[-15][0][15]{+28.74}       & \multicolumn{1}{c|}{\cellcolor{black!10}}       & \tgrad[-15][0][15]{+4.00}        & \multicolumn{1}{c|}{\cellcolor{black!10}}      & \cellcolor{black!10}             & \multicolumn{1}{c|}{\cellcolor{black!10}}      & \cellcolor{black!10}             & \multicolumn{1}{c|}{\cellcolor{black!10}}      & \cellcolor{black!10}             & \multicolumn{1}{c|}{\cellcolor{black!10}}      & \cellcolor{black!10}             & \multicolumn{1}{c|}{\cellcolor{black!10}}      & \cellcolor{black!10}             & \multicolumn{1}{c|}{\cellcolor{black!10}}      & \tgrad[0][50][100]{52.90}          \\
	& $\times$                      & $\checkmark$                 &                                  & \multicolumn{1}{c|}{\cellcolor{black!10}}       & \tgrad[-15][0][15]{+28.74}       & \multicolumn{1}{c|}{\tgrad[-15][0][15]{+0.36}}  & \tgrad[-15][0][15]{+7.34}        & \multicolumn{1}{c|}{\tgrad[-15][0][15]{-0.30}} & \tgrad[-15][0][15]{+0.90}        & \multicolumn{1}{c|}{\tgrad[-15][0][15]{+0.06}} & \tgrad[-15][0][15]{+0.17}        & \multicolumn{1}{c|}{\tgrad[-15][0][15]{+0.00}} & \cellcolor{black!10}             & \multicolumn{1}{c|}{\cellcolor{black!10}}      & \cellcolor{black!10}             & \multicolumn{1}{c|}{\cellcolor{black!10}}      & \cellcolor{black!10}             & \multicolumn{1}{c|}{\cellcolor{black!10}}      & \tgrad[0][50][100]{57.51}          \\
	& $\checkmark$                  & $\times$                     &                                  & \multicolumn{1}{c|}{\tgrad[-15][0][15]{+0.47}}  & \tgrad[-15][0][15]{+29.49}       & \multicolumn{1}{c|}{\cellcolor{black!10}}       & \tgrad[-15][0][15]{+4.11}        & \multicolumn{1}{c|}{\cellcolor{black!10}}      & \cellcolor{black!10}             & \multicolumn{1}{c|}{\cellcolor{black!10}}      & \cellcolor{black!10}             & \multicolumn{1}{c|}{\cellcolor{black!10}}      & \cellcolor{black!10}             & \multicolumn{1}{c|}{\cellcolor{black!10}}      & \cellcolor{black!10}             & \multicolumn{1}{c|}{\cellcolor{black!10}}      & \cellcolor{black!10}             & \multicolumn{1}{c|}{\cellcolor{black!10}}      & \tgrad[0][50][100]{54.26}          \\
	& $\checkmark$                  & $\checkmark$                 &                                  & \multicolumn{1}{c|}{\tgrad[-15][0][15]{+0.47}}  & \tgrad[-15][0][15]{+29.49}       & \multicolumn{1}{c|}{\tgrad[-15][0][15]{+0.13}}  & \tgrad[-15][0][15]{+7.45}        & \multicolumn{1}{c|}{\tgrad[-15][0][15]{-0.28}} & \tgrad[-15][0][15]{+0.88}        & \multicolumn{1}{c|}{\tgrad[-15][0][15]{+0.06}} & \tgrad[-15][0][15]{+0.17}        & \multicolumn{1}{c|}{\tgrad[-15][0][15]{+0.00}} & \cellcolor{black!10}             & \multicolumn{1}{c|}{\cellcolor{black!10}}      & \cellcolor{black!10}             & \multicolumn{1}{c|}{\cellcolor{black!10}}      & \cellcolor{black!10}             & \multicolumn{1}{c|}{\cellcolor{black!10}}      & \bfseries \tgrad[0][50][100]{58.63}\\\hhline{*{20}{-}}
	\multirow{4}{*}{Spanish}    & $\times$                      & $\times$                     & \multirow{4}{*}{34.57}           & \multicolumn{1}{c|}{\cellcolor{black!10}}       & \tgrad[-15][0][15]{+15.27}       & \multicolumn{1}{c|}{\cellcolor{black!10}}       & \tgrad[-15][0][15]{+0.28}        & \multicolumn{1}{c|}{\cellcolor{black!10}}      & \tgrad[-15][0][15]{+0.00}        & \multicolumn{1}{c|}{\cellcolor{black!10}}      & \cellcolor{black!10}             & \multicolumn{1}{c|}{\cellcolor{black!10}}      & \cellcolor{black!10}             & \multicolumn{1}{c|}{\cellcolor{black!10}}      & \cellcolor{black!10}             & \multicolumn{1}{c|}{\cellcolor{black!10}}      & \cellcolor{black!10}             & \multicolumn{1}{c|}{\cellcolor{black!10}}      & \tgrad[0][50][100]{50.13}          \\
	& $\times$                      & $\checkmark$                 &                                  & \multicolumn{1}{c|}{\cellcolor{black!10}}       & \tgrad[-15][0][15]{+15.27}       & \multicolumn{1}{c|}{\tgrad[-15][0][15]{-0.98}}  & \tgrad[-15][0][15]{+2.12}        & \multicolumn{1}{c|}{\tgrad[-15][0][15]{-0.08}} & \tgrad[-15][0][15]{+0.23}        & \multicolumn{1}{c|}{\tgrad[-15][0][15]{+0.00}} & \tgrad[-15][0][15]{+0.01}        & \multicolumn{1}{c|}{\tgrad[-15][0][15]{+0.00}} & \cellcolor{black!10}             & \multicolumn{1}{c|}{\cellcolor{black!10}}      & \cellcolor{black!10}             & \multicolumn{1}{c|}{\cellcolor{black!10}}      & \cellcolor{black!10}             & \multicolumn{1}{c|}{\cellcolor{black!10}}      & \tgrad[0][50][100]{51.14}          \\
	& $\checkmark$                  & $\times$                     &                                  & \multicolumn{1}{c|}{\tgrad[-15][0][15]{+8.91}}  & \tgrad[-15][0][15]{+16.05}       & \multicolumn{1}{c|}{\cellcolor{black!10}}       & \tgrad[-15][0][15]{+1.84}        & \multicolumn{1}{c|}{\cellcolor{black!10}}      & \tgrad[-15][0][15]{+0.03}        & \multicolumn{1}{c|}{\cellcolor{black!10}}      & \cellcolor{black!10}             & \multicolumn{1}{c|}{\cellcolor{black!10}}      & \cellcolor{black!10}             & \multicolumn{1}{c|}{\cellcolor{black!10}}      & \cellcolor{black!10}             & \multicolumn{1}{c|}{\cellcolor{black!10}}      & \cellcolor{black!10}             & \multicolumn{1}{c|}{\cellcolor{black!10}}      & \tgrad[0][50][100]{61.40}          \\
	& $\checkmark$                  & $\checkmark$                 &                                  & \multicolumn{1}{c|}{\tgrad[-15][0][15]{+8.91}}  & \tgrad[-15][0][15]{+16.05}       & \multicolumn{1}{c|}{\tgrad[-15][0][15]{-4.46}}  & \tgrad[-15][0][15]{+7.01}        & \multicolumn{1}{c|}{\tgrad[-15][0][15]{-0.64}} & \tgrad[-15][0][15]{+1.02}        & \multicolumn{1}{c|}{\tgrad[-15][0][15]{-0.15}} & \tgrad[-15][0][15]{+0.15}        & \multicolumn{1}{c|}{\tgrad[-15][0][15]{+0.00}} & \tgrad[-15][0][15]{+0.02}        & \multicolumn{1}{c|}{\tgrad[-15][0][15]{-0.00}} & \cellcolor{black!10}             & \multicolumn{1}{c|}{\cellcolor{black!10}}      & \cellcolor{black!10}             & \multicolumn{1}{c|}{\cellcolor{black!10}}      & \bfseries \tgrad[0][50][100]{62.48}\\\hhline{*{20}{-}}
	\multirow{4}{*}{Swedish}    & $\times$                      & $\times$                     & \multirow{4}{*}{23.81}           & \multicolumn{1}{c|}{\cellcolor{black!10}}       & \tgrad[-15][0][15]{+33.50}       & \multicolumn{1}{c|}{\cellcolor{black!10}}       & \tgrad[-15][0][15]{+1.37}        & \multicolumn{1}{c|}{\cellcolor{black!10}}      & \tgrad[-15][0][15]{+0.04}        & \multicolumn{1}{c|}{\cellcolor{black!10}}      & \tgrad[-15][0][15]{+0.01}        & \multicolumn{1}{c|}{\cellcolor{black!10}}      & \cellcolor{black!10}             & \multicolumn{1}{c|}{\cellcolor{black!10}}      & \cellcolor{black!10}             & \multicolumn{1}{c|}{\cellcolor{black!10}}      & \cellcolor{black!10}             & \multicolumn{1}{c|}{\cellcolor{black!10}}      & \tgrad[0][50][100]{58.76}          \\
	& $\times$                      & $\checkmark$                 &                                  & \multicolumn{1}{c|}{\cellcolor{black!10}}       & \tgrad[-15][0][15]{+33.50}       & \multicolumn{1}{c|}{\tgrad[-15][0][15]{-8.71}}  & \tgrad[-15][0][15]{+10.63}       & \multicolumn{1}{c|}{\tgrad[-15][0][15]{-0.62}} & \tgrad[-15][0][15]{+1.07}        & \multicolumn{1}{c|}{\tgrad[-15][0][15]{-0.02}} & \tgrad[-15][0][15]{+0.13}        & \multicolumn{1}{c|}{\tgrad[-15][0][15]{+0.00}} & \tgrad[-15][0][15]{+0.01}        & \multicolumn{1}{c|}{\tgrad[-15][0][15]{+0.00}} & \cellcolor{black!10}             & \multicolumn{1}{c|}{\cellcolor{black!10}}      & \cellcolor{black!10}             & \multicolumn{1}{c|}{\cellcolor{black!10}}      & \tgrad[0][50][100]{59.83}          \\
	& $\checkmark$                  & $\times$                     &                                  & \multicolumn{1}{c|}{\tgrad[-15][0][15]{+4.86}}  & \tgrad[-15][0][15]{+36.67}       & \multicolumn{1}{c|}{\cellcolor{black!10}}       & \tgrad[-15][0][15]{+1.89}        & \multicolumn{1}{c|}{\cellcolor{black!10}}      & \tgrad[-15][0][15]{+0.18}        & \multicolumn{1}{c|}{\cellcolor{black!10}}      & \tgrad[-15][0][15]{+0.01}        & \multicolumn{1}{c|}{\cellcolor{black!10}}      & \cellcolor{black!10}             & \multicolumn{1}{c|}{\cellcolor{black!10}}      & \cellcolor{black!10}             & \multicolumn{1}{c|}{\cellcolor{black!10}}      & \cellcolor{black!10}             & \multicolumn{1}{c|}{\cellcolor{black!10}}      & \tgrad[0][50][100]{67.46}          \\
	& $\checkmark$                  & $\checkmark$                 &                                  & \multicolumn{1}{c|}{\tgrad[-15][0][15]{+4.86}}  & \tgrad[-15][0][15]{+36.67}       & \multicolumn{1}{c|}{\tgrad[-15][0][15]{-12.97}} & \tgrad[-15][0][15]{+15.74}       & \multicolumn{1}{c|}{\tgrad[-15][0][15]{-1.20}} & \tgrad[-15][0][15]{+2.33}        & \multicolumn{1}{c|}{\tgrad[-15][0][15]{-0.05}} & \tgrad[-15][0][15]{+0.27}        & \multicolumn{1}{c|}{\tgrad[-15][0][15]{+0.00}} & \tgrad[-15][0][15]{+0.01}        & \multicolumn{1}{c|}{\tgrad[-15][0][15]{+0.00}} & \tgrad[-15][0][15]{+0.00}        & \multicolumn{1}{c|}{\tgrad[-15][0][15]{+0.00}} & \cellcolor{black!10}             & \multicolumn{1}{c|}{\cellcolor{black!10}}      & \bfseries \tgrad[0][50][100]{69.53}
\end{tabular}

}
\captionof{table}{Evolution of the morphological micro-$F_1$ score throughout iterative application of knockout and optionally reification, optionally preceded by annealing, starting from the 32ki BPE tokenisers of \autoref{tab:final}. Note how reification causes bigger knockout gains and annealing causes bigger reification losses.}
\label{tab:results-per-iteration}
\end{center}
\end{minipage}

\begin{center}
\begin{minipage}{0.45\linewidth}
	\scalebox{0.825}{
\begin{tabular}{l||cccc}
	& \multicolumn{1}{c|}{$\times$ / $\times$} & \multicolumn{1}{c|}{$\times$ / $\checkmark$} & \multicolumn{1}{c|}{$\checkmark$ / $\times$} & $\checkmark$ / $\checkmark$\\\hhline{*{5}{=}}
	Catalan    & \multicolumn{1}{c|}{$\num{27885}$}    & \multicolumn{1}{c|}{$\num{28193}$}        & \multicolumn{1}{c|}{$\num{35484}$}        & $\num{34653}$           \\
	Czech      & \multicolumn{1}{c|}{$\num{29463}$}    & \multicolumn{1}{c|}{$\num{29660}$}        & \multicolumn{1}{c|}{$\num{46135}$}        & $\num{45925}$           \\
	English    & \multicolumn{1}{c|}{$\num{29721}$}    & \multicolumn{1}{c|}{$\num{29227}$}        & \multicolumn{1}{c|}{$\num{46223}$}        & $\num{44508}$           \\
	Finnish    & \multicolumn{1}{c|}{$\num{31234}$}    & \multicolumn{1}{c|}{$\num{32332}$}        & \multicolumn{1}{c|}{$\num{48075}$}        & $\num{48535}$           \\
	French     & \multicolumn{1}{c|}{$\num{28924}$}    & \multicolumn{1}{c|}{$\num{28722}$}        & \multicolumn{1}{c|}{$\num{45831}$}        & $\num{43252}$           \\
	German     & \multicolumn{1}{c|}{$\num{30448}$}    & \multicolumn{1}{c|}{$\num{30715}$}        & \multicolumn{1}{c|}{$\num{47397}$}        & $\num{47570}$           \\
	Hungarian  & \multicolumn{1}{c|}{$\num{29557}$}    & \multicolumn{1}{c|}{$\num{29743}$}        & \multicolumn{1}{c|}{$\num{46497}$}        & $\num{45761}$           \\
	Italian    & \multicolumn{1}{c|}{$\num{31048}$}    & \multicolumn{1}{c|}{$\num{32447}$}        & \multicolumn{1}{c|}{$\num{47856}$}        & $\num{48957}$           \\
	Polish     & \multicolumn{1}{c|}{$\num{31083}$}    & \multicolumn{1}{c|}{$\num{32271}$}        & \multicolumn{1}{c|}{$\num{37641}$}        & $\num{38876}$           \\
	Portuguese & \multicolumn{1}{c|}{$\num{28377}$}    & \multicolumn{1}{c|}{$\num{29181}$}        & \multicolumn{1}{c|}{$\num{44860}$}        & $\num{42082}$           \\
	Russian    & \multicolumn{1}{c|}{$\num{31073}$}    & \multicolumn{1}{c|}{$\num{32104}$}        & \multicolumn{1}{c|}{$\num{47847}$}        & $\num{48099}$           \\
	S/C/B      & \multicolumn{1}{c|}{$\num{31545}$}    & \multicolumn{1}{c|}{$\num{34230}$}        & \multicolumn{1}{c|}{$\num{31587}$}        & $\num{34265}$           \\
	Spanish    & \multicolumn{1}{c|}{$\num{30127}$}    & \multicolumn{1}{c|}{$\num{31552}$}        & \multicolumn{1}{c|}{$\num{46672}$}        & $\num{47368}$           \\
	Swedish    & \multicolumn{1}{c|}{$\num{29366}$}    & \multicolumn{1}{c|}{$\num{28836}$}        & \multicolumn{1}{c|}{$\num{39523}$}        & $\num{38169}$           
\end{tabular}
	}
	\captionof{table}{Vocabulary size $|V|$ after the last iteration for each of the tokenisers in \autoref{tab:results-per-iteration}.}
	\label{tab:vocab-sizes}
\end{minipage}
\begin{minipage}{0.52\linewidth}
	\includegraphics[width=\linewidth, trim={0 0.5em 0 0},clip]{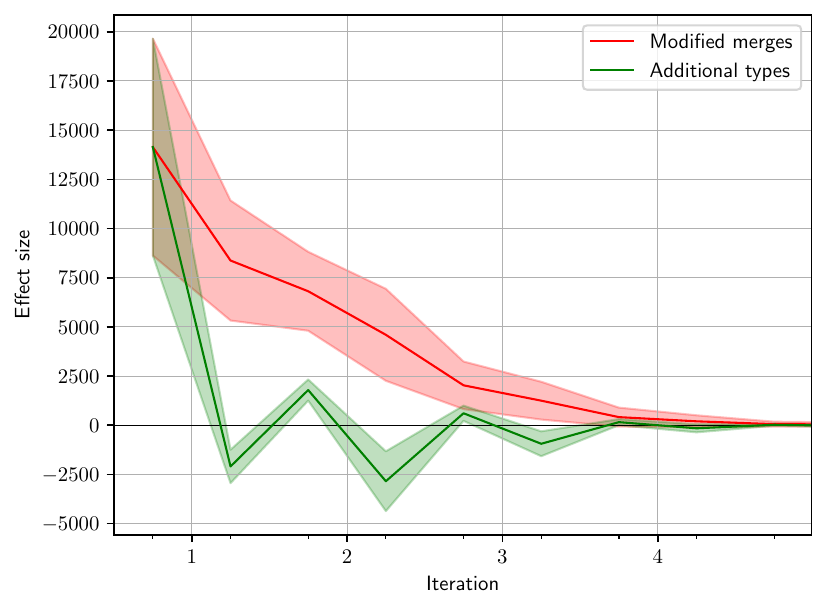}
	\captionof{figure}{Mean and std across languages of the amount of changes to the vocabulary and merges throughout iterations.}
	\label{fig:modifications}
\end{minipage}
\end{center}

\twocolumn

\begin{figure*}
\begin{subfigure}{0.3\linewidth}
	\includegraphics[width=\linewidth]{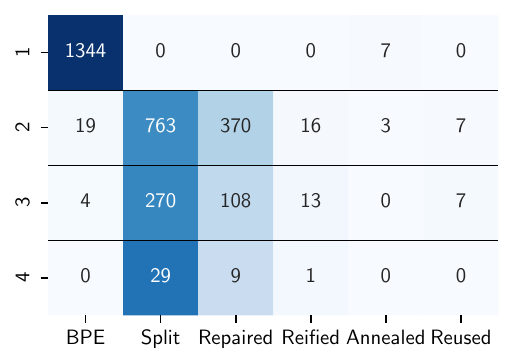}
	
	\vspace*{-0.5em}
	\caption{Polish}
	\vspace*{0.25em}
\end{subfigure}	
\begin{subfigure}{0.3\linewidth}
	\includegraphics[width=\linewidth]{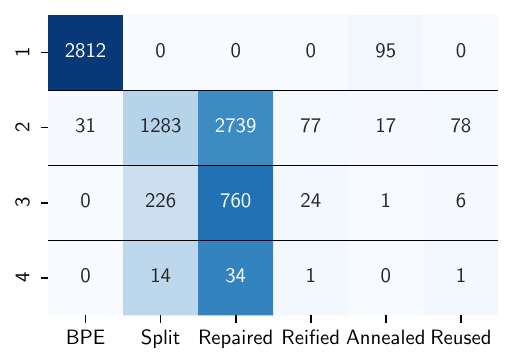}
	
	\vspace*{-0.5em}
	\caption{French}
	\vspace*{0.25em}
\end{subfigure}	
\begin{subfigure}{0.3\linewidth}
	\includegraphics[width=\linewidth]{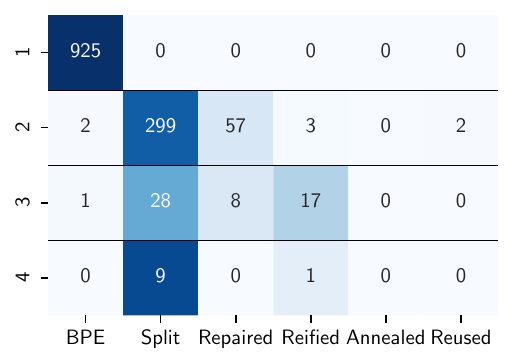}
	
	\vspace*{-0.5em}
	\caption{S/C/B}
	\vspace*{0.25em}
\end{subfigure}	
\begin{subfigure}{0.3\linewidth}
	\includegraphics[width=\linewidth]{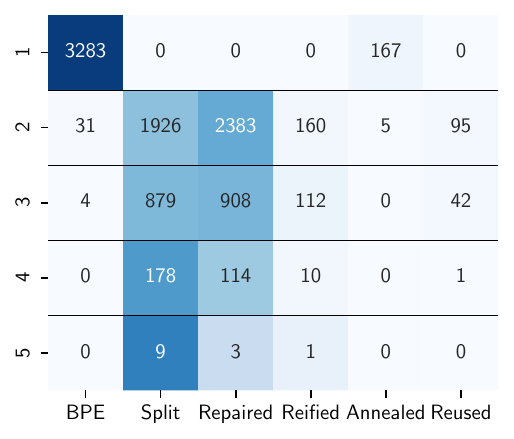}
	
	\vspace*{-0.5em}
	\caption{Catalan}
	\vspace*{0.25em}
\end{subfigure}	
\begin{subfigure}{0.3\linewidth}
	\includegraphics[width=\linewidth]{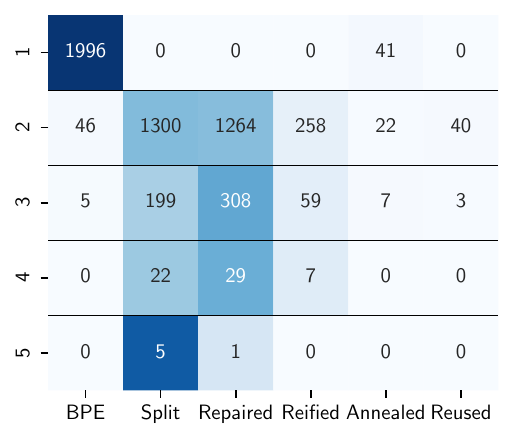}
	
	\vspace*{-0.5em}
	\caption{Spanish}
	\vspace*{0.25em}
\end{subfigure}	
\begin{subfigure}{0.3\linewidth}
	\includegraphics[width=\linewidth]{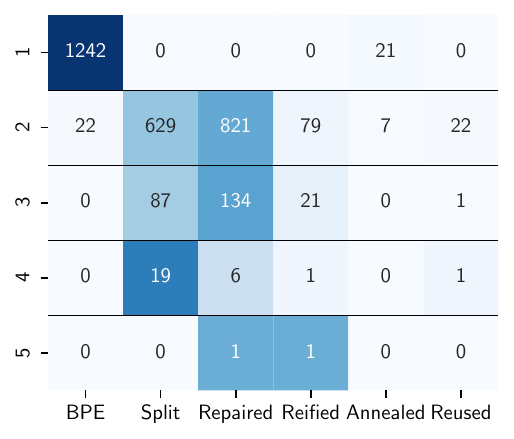}

	\vspace*{-0.5em}
	\caption{Finnish}
	\vspace*{0.25em}
\end{subfigure}	
\begin{subfigure}{0.3\linewidth}
	\includegraphics[width=\linewidth]{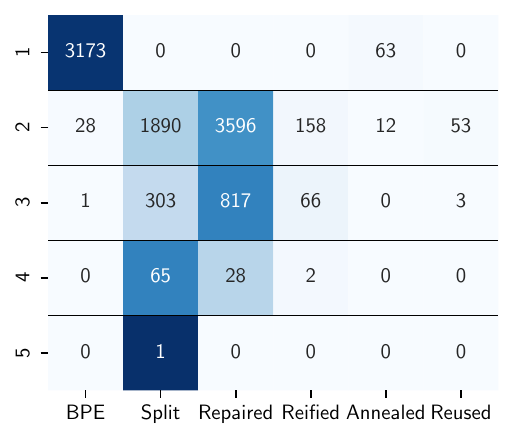}

	\vspace*{-0.5em}
	\caption{Portuguese}
	\vspace*{0.25em}
\end{subfigure}	
\begin{subfigure}{0.3\linewidth}
	\includegraphics[width=\linewidth]{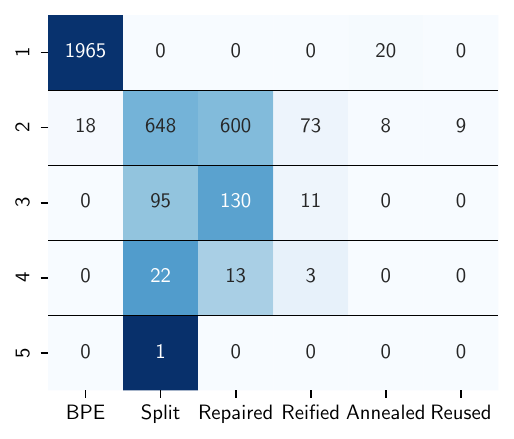}

	\vspace*{-0.5em}
	\caption{German}
	\vspace*{0.25em}
\end{subfigure}	
\begin{subfigure}{0.3\linewidth}
	\includegraphics[width=\linewidth]{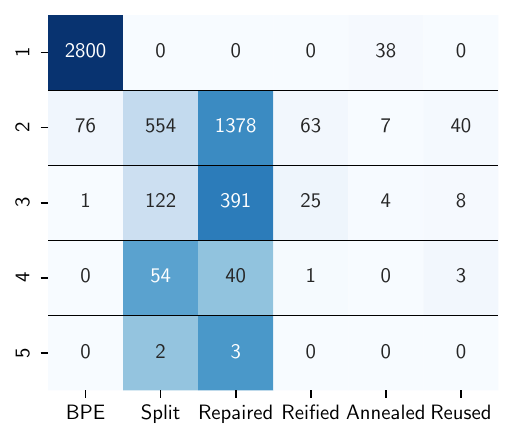}

	\vspace*{-0.5em}
	\caption{Hungarian}
	\vspace*{0.25em}
\end{subfigure}	
\begin{subfigure}{0.3\linewidth}
	\includegraphics[width=\linewidth]{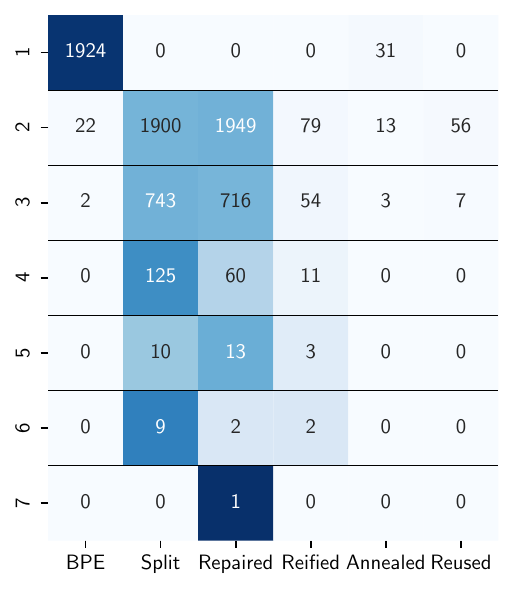}

	\vspace*{-0.5em}
	\caption{Czech}
	\vspace*{0.25em}
\end{subfigure}	
\begin{subfigure}{0.3\linewidth}
	\includegraphics[width=\linewidth]{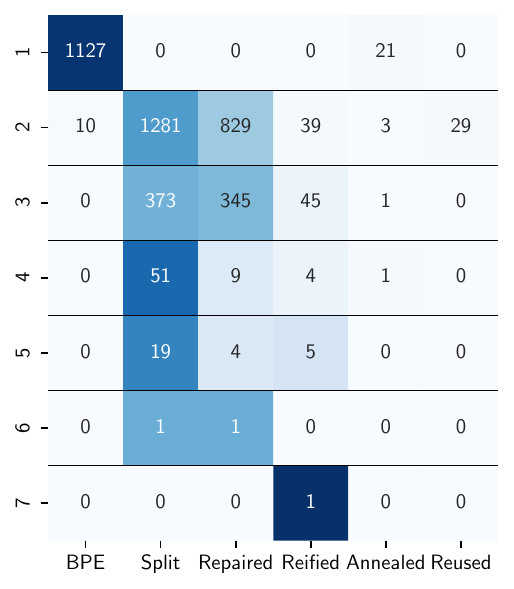}

	\vspace*{-0.5em}
	\caption{Italian}
	\vspace*{0.25em}
\end{subfigure}	
\begin{subfigure}{0.3\linewidth}
	\includegraphics[width=\linewidth]{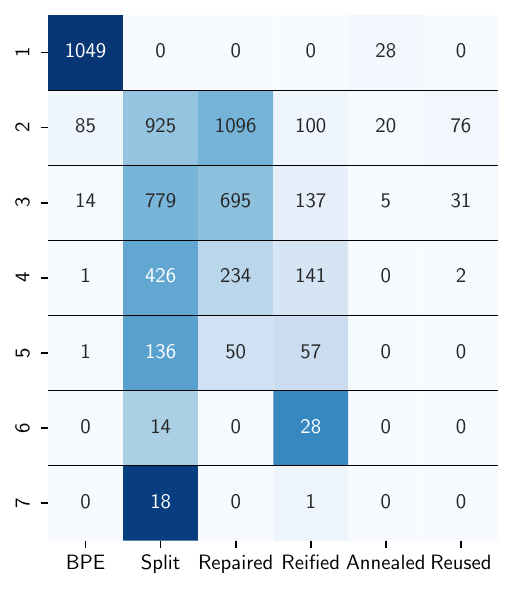}

	\vspace*{-0.5em}
	\caption{Russian}
	\vspace*{0.25em}
\end{subfigure}	
\begin{subfigure}{0.3\linewidth}
	\includegraphics[width=\linewidth]{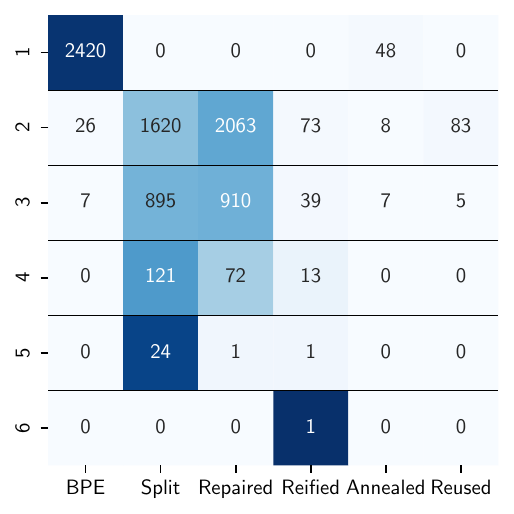}

	\vspace*{-0.5em}
	\caption{English}
	\vspace*{0.25em}
\end{subfigure}	
\hspace{1.65em}
\begin{subfigure}{0.3\linewidth}
	\includegraphics[width=\linewidth]{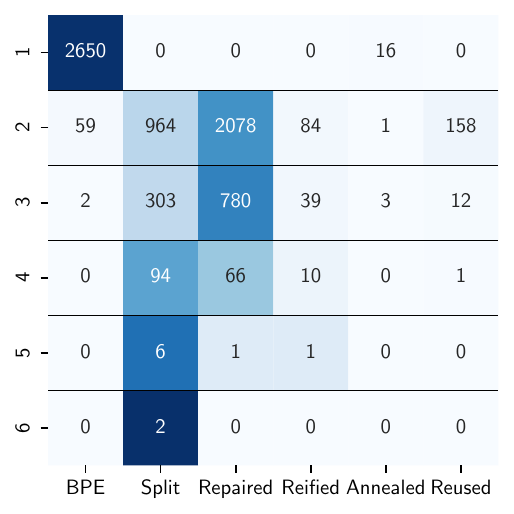}

	\vspace*{-0.5em}
	\caption{Swedish}
	\vspace*{0.25em}
\end{subfigure}	
\begin{minipage}{0.365\linewidth}
	\addtocounter{figure}{-1}
	\captionof{figure}{Amount of merges knocked out per iteration of knockout in each ReBPE tokeniser (i.e.\ with annealing before and reification between), stratified by how the merges came into existence before. "Split" means a merge was made when knockout split one of the tokens of an existing merge into two parts, making that merge a tuple merge (it is not necessarily a tuple merge when it is knocked out since reification could have contracted the rest of the tuple). "Reified" denotes a binary merge created by reification. "Reused" denotes a binary merge used in some preceding reification step, at which point it somehow already existed.\vspace{15em}}
	\label{fig:merge-explanations}
\end{minipage}
\end{figure*}

\end{document}